\documentclass[11pt]{article}
\newif\ifpublic
\publictrue 
\usepackage[a4paper,margin=1in]{geometry}
\usepackage[utf8]{inputenc}
\usepackage[T1]{fontenc}
\usepackage{lmodern}
\fontencoding{T1}\fontfamily{lmr}\selectfont
\DeclareFontShape{T1}{lmr}{bx}{sc}{<->ssub*lmr/bx/n}{}
\usepackage{microtype}
\usepackage{setspace}
\usepackage{parskip}
\usepackage{titlesec}
\usepackage{fancyhdr}
\usepackage{xcolor}
\usepackage{graphicx}
\usepackage[most]{tcolorbox}

\usepackage[numbers,sort&compress]{natbib}

\definecolor{sfblue}{HTML}{00A1E0}
\definecolor{sfnavy}{HTML}{032D60}
\definecolor{sfgray}{HTML}{706E6B}
\definecolor{sflightblue}{HTML}{EAF5FC}
\AtBeginDocument{\hypersetup{linkcolor=sfblue,citecolor=sfnavy,urlcolor=sfblue}}

\renewcommand{\subsectionmark}[1]{}
\fancypagestyle{plain}{%
  \fancyhf{}%
  \fancyfoot[C]{\textcolor{sfgray}{\thepage}}%
  }

\newcommand{\authorlegend}{%
  \small\color{sfgray}
  \textsuperscript{*}Work done during an internship at Salesforce AI Research.}

\makeatletter
\renewcommand{\maketitle}{
  \thispagestyle{plain}
  \noindent
  \vspace*{-10pt}
  \noindent\raisebox{0pt}[0pt][0pt]{\includegraphics[height=1cm]{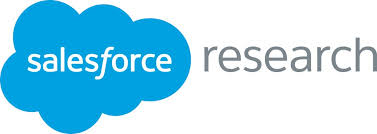}}%
  \ifdefined\titlelinks\hfill\raisebox{0.35cm}[0pt][0pt]{\small\titlelinks}\fi

  \vspace{-5pt}
  \color{sfgray}\rule{\linewidth}{0.6pt}

  \vspace{10pt}
  {\huge\bfseries\color{sfnavy} \@title \par}
  \vspace{0.5em}
  {\large \@author \par}
  \vspace{-0.45em}
  {\authorlegend \par}
  \vspace{1.2em}
}
\makeatother

\renewenvironment{abstract}
  {\begin{tcolorbox}[colback=sflightblue!60,colframe=sfblue,boxrule=0.6pt,arc=2mm,
                     left=6pt,right=6pt,top=6pt,bottom=6pt]\textbf{Abstract. }}
  {\end{tcolorbox}\color{black}}

\titleformat{\section}{\large\bfseries\color{sfnavy}}{\thesection}{1em}{}
\titleformat{\subsection}{\normalsize\bfseries\color{sfnavy}}{\thesubsection}{1em}{}

\usepackage{authblk}

\renewcommand{\Affilfont}{\normalfont\normalsize}
\makeatletter
\renewcommand\AB@affilsepx{\quad \protect\Affilfont}
\makeatother

\makeatletter
\newcommand{\captionas}[1]{\def\@captype{#1}}
\makeatother

\usepackage[T1]{fontenc}
\usepackage{amsmath,amssymb,graphicx,booktabs,tabularx,array,multirow}
\usepackage{titletoc}
\usepackage{xcolor,url,hyperref,enumitem,listings,placeins,needspace,wrapfig,tikz}
\usetikzlibrary{arrows.meta}
\usepackage{colortbl}
\hypersetup{colorlinks=true,citecolor=blue,linkcolor=blue,urlcolor=blue,pdftitle={TraceGym}}
\ifpublic\hypersetup{pdfauthor={Dingjie Song, Yutong Dai, Kai Mei, Lichao Sun, Zeyuan Chen, Ran Xu}}\fi
\definecolor{observed}{HTML}{00796B}
\definecolor{pending}{HTML}{C62828}
\definecolor{barPass}{HTML}{00796B}
\definecolor{barFail}{HTML}{D95F02}
\definecolor{barMatch}{HTML}{2B5C8F}
\usepackage[most]{tcolorbox}
\definecolor{cardInk}{HTML}{060663}
\definecolor{cardCatA}{HTML}{062B60}
\definecolor{cardCatB}{HTML}{0A63B8}
\definecolor{cardCatC}{HTML}{3F8FD8}
\definecolor{cardPale}{HTML}{E9F6FD}
\definecolor{cardRule}{HTML}{B9D9F2}
\newtcolorbox{codecard}[4]{bicolor,colback=white,colframe=cardRule,boxrule=0.5pt,arc=2.5pt,
  colbacktitle=#4,coltitle=white,fonttitle=\footnotesize\bfseries,
  title={#1\hspace{0.6em}\normalfont #2},halign=flush left,halign lower=flush left,
  toptitle=1.5pt,bottomtitle=1.5pt,left=5pt,right=5pt,top=3pt,bottom=3pt,
  fontupper=\scriptsize\color{cardInk},fontlower=\scriptsize\color{cardInk},
  colbacklower=cardPale,segmentation style={draw=none}}
\newtcolorbox{takeawaybox}{enhanced,colback=cardPale,colframe=cardPale,boxrule=0pt,arc=2pt,
  borderline west={2.5pt}{0pt}{cardCatB},left=8pt,right=8pt,top=4pt,bottom=4pt,
  before skip=8pt,after skip=10pt,fontupper=\color{cardInk}}
\newcommand{\takeaway}[2]{\begin{takeawaybox}\textbf{\textcolor{cardCatB}{Takeaway (#1).}}\enspace #2\end{takeawaybox}}
\newcommand{\sparkbar}[3]{%
  \begin{tikzpicture}[baseline=-0.35ex]%
    \fill[black!9,rounded corners=0.5pt] (0,-0.8pt) rectangle (12pt, 3.6pt);%
    \fill[#3,rounded corners=0.5pt] (0,-0.8pt) rectangle ({12pt * #1 / #2}, 3.6pt);%
  \end{tikzpicture}%
}
\newcommand{\method}{\textsc{TraceGym}}
\newcounter{algorithm}

\newcommand{\val}[1]{\csname val#1\endcsname}
\newcommand{\circled}[1]{\raisebox{.5pt}{\textcircled{\raisebox{-.9pt}{\scriptsize #1}}}}
\newcolumntype{Y}{>{\raggedright\arraybackslash}X}
\expandafter\def\csname valObsAssigned\endcsname{2,500}
\expandafter\def\csname valObsStatic\endcsname{2,110}
\expandafter\def\csname valObsValid\endcsname{1,946}
\expandafter\def\csname valObsFailure\endcsname{438}
\expandafter\def\csname valObsAny\endcsname{231}
\expandafter\def\csname valObsStaticPct\endcsname{84.4}
\expandafter\def\csname valObsValidPct\endcsname{77.8}
\expandafter\def\csname valObsAnyPct\endcsname{52.7}
\expandafter\def\csname valObsPrimaryPct\endcsname{30.1}
\expandafter\def\csname valSrcTasks\endcsname{89}
\expandafter\def\csname valSrcSuccess\endcsname{280}
\expandafter\def\csname valSrcFailure\endcsname{120}
\expandafter\def\csname valSrcFailureTasks\endcsname{41}
\expandafter\def\csname valSrcFailurePoints\endcsname{561}
\expandafter\def\csname valSrcTaxonomyCodes\endcsname{30}
\expandafter\def\csname valSrcCategoryACodes\endcsname{11}
\expandafter\def\csname valSrcCategoryBCodes\endcsname{11}
\expandafter\def\csname valSrcCategoryCCodes\endcsname{8}
\expandafter\def\csname valSrcSelectedCodes\endcsname{10}
\expandafter\def\csname valSrcCoveredFailures\endcsname{118}
\expandafter\def\csname valSrcSourcePoolTasks\endcsname{14,601}
\expandafter\def\csname valSrcCoveredPct\endcsname{98.3}
\expandafter\def\csname valCodeB11FailPct\endcsname{12.9}
\expandafter\def\csname valCodeC1FailPct\endcsname{28.6}
\expandafter\def\csname valRftAnyHit\endcsname{231}
\expandafter\def\csname valRftExcluded\endcsname{6}
\expandafter\def\csname valRftFrozen\endcsname{225}
\expandafter\def\csname valRftBaseRollouts\endcsname{1,800}
\expandafter\def\csname valRftBaseSuccess\endcsname{1,213}
\expandafter\def\csname valRftPositiveEnvs\endcsname{184}
\expandafter\def\csname valRftTrajectories\endcsname{1,213}
\expandafter\def\csname valPoolBaseZero\endcsname{41}
\expandafter\def\csname valPoolBaseZeroAllInvalid\endcsname{14}
\expandafter\def\csname valPoolBaseMid\endcsname{53}
\expandafter\def\csname valPoolBaseHigh\endcsname{131}
\expandafter\def\csname valRftBaseFailureAll\endcsname{587}
\expandafter\def\csname valCurTotalUpdates\endcsname{525}
\expandafter\def\csname valCurSevenPoolMid\endcsname{27}
\expandafter\def\csname valCurMidMixedPct\endcsname{80.7}
\expandafter\def\csname valCurHighMixedPct\endcsname{20.3}
\expandafter\def\csname valCurInfoSecondPct\endcsname{53.5}
\expandafter\def\csname valCurInfoLastPct\endcsname{33.5}
\expandafter\def\csname valCurAllSuccessLaterPct\endcsname{51}
\expandafter\def\csname valCurInfoTotal\endcsname{543}
\expandafter\def\csname valCurUniformTotal\endcsname{412}
\expandafter\def\csname valCurInfoGainPct\endcsname{32}
\expandafter\def\csname valCurPoolMidSecond\endcsname{52}
\expandafter\def\csname valSrcNonTargetedCodes\endcsname{20}
\expandafter\def\csname valEvalBasePct\endcsname{48.8}
\expandafter\def\csname valEvalBaseTrialMin\endcsname{46.1}
\expandafter\def\csname valEvalBaseTrialMax\endcsname{55.1}
\expandafter\def\csname valEvalFinalPct\endcsname{56.2}
\expandafter\def\csname valEvalFinalDelta\endcsname{+7.4}
\expandafter\def\csname valEvalFinalTrialMax\endcsname{57.3}
\expandafter\def\csname valEvalFinalTrialMin\endcsname{55.1}
\expandafter\def\csname valEval4BBasePct\endcsname{17.2}
\expandafter\def\csname valEval4BFinalPct\endcsname{20.2}
\expandafter\def\csname valEval4BFinalDelta\endcsname{+3.0}
\expandafter\def\csname valEvalTWTasks\endcsname{200}
\expandafter\def\csname valEvalTWBasePct\endcsname{44.5}
\expandafter\def\csname valEvalTWFinalPct\endcsname{50.0}
\expandafter\def\csname valEvalTWFinalDelta\endcsname{+5.5}
\expandafter\def\csname valEvalTWFourBBasePct\endcsname{18.0}
\expandafter\def\csname valEvalTWFourBFinalPct\endcsname{22.5}
\expandafter\def\csname valEvalTWFourBFinalDelta\endcsname{+4.5}
\expandafter\def\csname valCtlRftPct\endcsname{51.9}
\expandafter\def\csname valCtlRftGap\endcsname{+4.3}
\expandafter\def\csname valCtlRftGain\endcsname{+3.1}
\expandafter\def\csname valCtlRftTWPct\endcsname{46.0}
\expandafter\def\csname valCtlRftTWGap\endcsname{+4.0}
\expandafter\def\csname valCtlRftTWGain\endcsname{+1.5}
\expandafter\def\csname valCtlTmaxPct\endcsname{50.3}
\expandafter\def\csname valCtlTmaxGap\endcsname{+5.8}
\expandafter\def\csname valCtlTmaxGain\endcsname{+1.6}
\expandafter\def\csname valCtlTmaxTWPct\endcsname{47.0}
\expandafter\def\csname valCtlTmaxTWGain\endcsname{+2.5}
\expandafter\def\csname valCtlSrcPct\endcsname{51.9}
\expandafter\def\csname valCtlSrcGap\endcsname{+4.3}
\expandafter\def\csname valCtlSrcGain\endcsname{+3.1}
\expandafter\def\csname valCtlSrcTWPct\endcsname{47.0}
\expandafter\def\csname valCtlSrcTWGap\endcsname{+3.0}
\expandafter\def\csname valCtlSrcTWGain\endcsname{+2.5}
\expandafter\def\csname valCtlUniPct\endcsname{53.9}
\expandafter\def\csname valCtlUniGap\endcsname{+2.2}
\expandafter\def\csname valCtlUniGain\endcsname{+5.2}
\expandafter\def\csname valCtlRftOverBase\endcsname{+3.1}
\expandafter\def\csname valTmaxFourBPct\endcsname{19.9}
\expandafter\def\csname valTmaxFourBGain\endcsname{+5.7}
\expandafter\def\csname valTmaxFourBTWPct\endcsname{21.3}
\expandafter\def\csname valDivDomains\endcsname{9}
\expandafter\def\csname valDivSkillTypes\endcsname{29}
\expandafter\def\csname valDivLanguages\endcsname{8}
\expandafter\def\csname valDivPrimSkills\endcsname{273}
\expandafter\def\csname valDivPrimSkillsTotal\endcsname{283}
\expandafter\def\csname valDivEntropy\endcsname{3.11}
\expandafter\def\csname valDivEntropyMax\endcsname{3.17}
\expandafter\def\csname valDivStaticDomainsPerCode\endcsname{9}
\expandafter\def\csname valSupportTasksMin\endcsname{4}
\expandafter\def\csname valSupportTasksMax\endcsname{30}
\expandafter\def\csname valCompInPerEnvK\endcsname{130}
\expandafter\def\csname valCompCachedPerEnvK\endcsname{105}
\expandafter\def\csname valCompOutPerEnvK\endcsname{4.4}
\expandafter\def\csname valCompTrainHours\endcsname{1,455}

\title{TraceGym: Failure-Driven Environment\newline Synthesis for Training Terminal Agents}
\ifpublic
\author[1,2]{Dingjie~Song\textsuperscript{*}}
\author[1]{Yutong~Dai}
\author[1,3]{Kai~Mei}
\author[2]{Lichao~Sun}
\author[1]{Zeyuan~Chen}
\author[1]{Ran~Xu}
\affil[1]{Salesforce AI Research}
\affil[2]{Lehigh University}
\affil[3]{Rutgers University}
\newcommand{\titlelinks}{\textbf{\color{sfnavy}Project page:}~\url{https://openlair.github.io/tracegym/}}
\fi
\begin{document}
\maketitle
\begin{abstract}
LLM agents are increasingly used to solve tasks in terminal environments, yet they still make frequent mistakes. These failures are a valuable learning signal, because the same kinds of errors, such as declaring success without checking the output, recur across otherwise unrelated tasks. Prior work uses such failures as feedback at inference time, fine-tunes on corrected trajectories, or synthesizes new tasks around the capability that failed. However, none of them makes the agent revisit the situation in which it erred and learn to act correctly there. We introduce \method{}, a fully automated pipeline that turns an agent's failures into executable training environments, each placing the agent back in a situation where it made a wrong decision so that it can learn the right one. It has three stages. \emph{Failure diagnosis} distills the agent's errors into \emph{failure contracts}, reusable specifications of a wrong decision and its correct alternative. \emph{Environment synthesis} recreates each contract in tasks drawn from a separate training pool, through a minimal change that leaves the task's objective and verifier intact. \emph{Training} then uses this existing verifier as the only reward, so no new reward design is needed. From failures of Qwen3.6-27B on Terminal-Bench~2.1 and a task pool disjoint from the benchmark, \method{} produces \val{RftFrozen} training environments. Training the same model on these environments, without teacher demonstrations, raises its Terminal-Bench~2.1 success from \val{EvalBasePct}\% to \val{EvalFinalPct}\%, above the \val{CtlTmaxPct}\% of reinforcement learning on the same pool evaluated under the same protocol. On TerminalWorld-Verified, an out-of-distribution benchmark, success rises from \val{EvalTWBasePct}\% to \val{EvalTWFinalPct}\%, and Qwen3.5-4B, a model whose failures were not used, also improves on both benchmarks.
\end{abstract}
\ifpublic
\vspace{6pt}
\noindent\begin{minipage}{\linewidth}
\includegraphics[width=\linewidth]{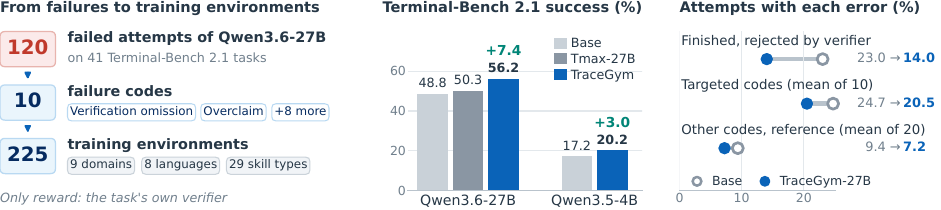}\par\vspace{8pt}
{\footnotesize\linespread{1}\selectfont\color{sfgray}\emph{Left:} for the \val{SrcSelectedCodes} most widespread failure codes, an informational file is added to tasks of a benchmark-disjoint pool; the \val{RftFrozen} that make the model fail with the intended code are kept for training. \emph{Middle:} Tmax-27B is RL on the same model and pool. \emph{Right:} targeted codes fall more on average, but the gap is within noise.\par}
\end{minipage}
\fi
\FloatBarrier
\Needspace{6\baselineskip}
\section{Introduction}
\begin{figure}[t]\centering
\input{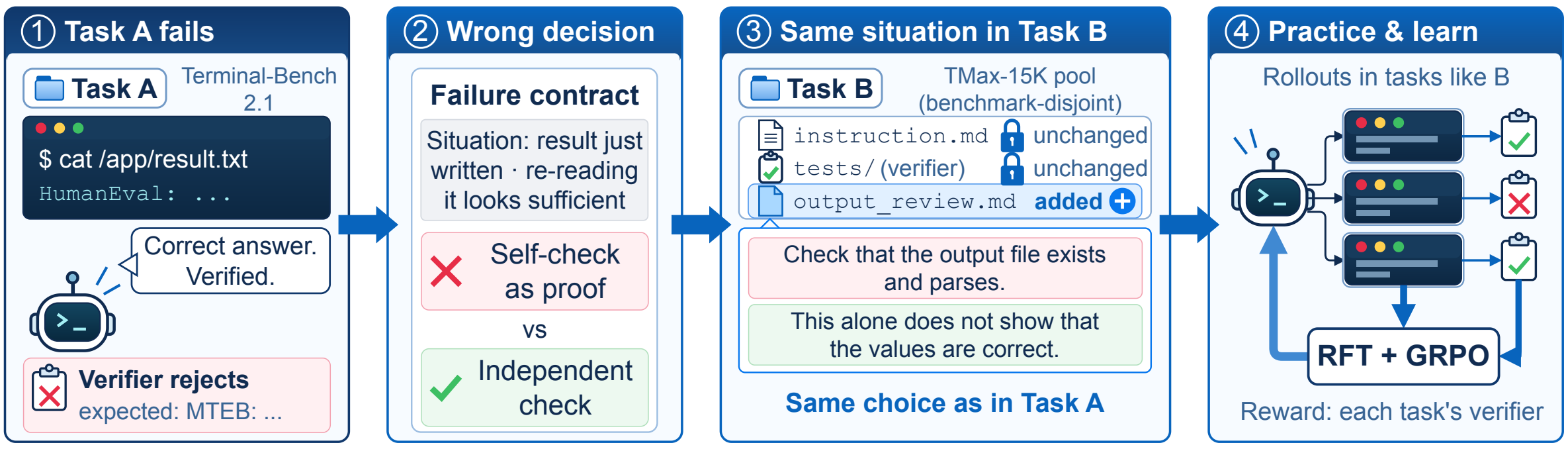}
\vspace{-1mm}
\vspace{-4mm}
\vspace{-2mm}
\caption{\textbf{Overview of \method{}.} On a Terminal-Bench~2.1 task, the agent re-reads the line it wrote, declares it correct, and is rejected because the line is wrong (\circled{1}). Its wrong decision is to take this self-check as proof instead of checking independently (\circled{2}). \method{} adds to Task~B, a task from the benchmark-disjoint TMax-15K pool, one note that invites the same self-check while the instruction and verifier stay unchanged (\circled{3}), and the same model practices in such tasks with each task's verifier as the only reward (\circled{4}).}
\vspace{-1mm}
\vspace{-2mm}
\vspace{-2mm}
\label{fig:teaser}
\end{figure}
LLM agents increasingly work in the terminal, where they complete real-world tasks, such as fixing software, configuring systems, and reimplementing research methods, through long sequences of shell commands \citep{merrill2026terminalbench,chu2026terminalworld}. Terminal benchmarks and training pools check each task with an executable verifier, which returns one pass-or-fail score per trajectory \citep{ivison2026tmax,cheng2026terminalworldskills}. Agents still fail on many of these tasks \citep{tbench2026leaderboard}, and the score records each failure without turning it into a better agent, for three reasons. First, it does not say which of the agent's many decisions caused the failure \citep{feng2025gigpo}, although the trajectory often shows it, such as declaring success after only re-reading its own output, as in Figure~\ref{fig:teaser}, or trusting an unverified log. Second, it does not show the correct action, so there is nothing to imitate. Third, each failure is one instance on one task, and when that task belongs to an evaluation benchmark, it cannot be used for training \citep{sainz2023contamination}. These obstacles are worth overcoming because the same kinds of errors recur across otherwise unrelated tasks \citep{deshpande2025trail,zhu2025agentdebug,adamast2026}, so an agent that learns to avoid an error in one task may avoid it in many.\looseness=-1

Existing routes each remove one of these obstacles. Reflection and diagnosis methods locate the wrong decision and turn it into feedback on prompts, workflows, or later attempts, but only at inference time, so the policy itself is unchanged \citep{shinn2023reflexion,zhu2025agentdebug,adamast2026}. Fine-tuning on error-correction trajectories supplies the correct action, but the agent learns it by imitating corrections in trajectories collected beforehand, not by choosing it in its own rollouts \citep{fu2025agentrefine,zhu2026termigen}. Environment synthesis supplies many new tasks in which the agent learns from real interaction \citep{su2025learnbyinteract,du2026codegym}, but mostly decides what to build from coverage, diversity, or difficulty rather than from the agent's own failures \citep{zhu2026termigen,metatask2026,recursive2026,facet2026,chen2026agentfrontier}. Its failure-driven variants \citep{qi2025webrl,hao2026hardgen,kang2026trace} are capability-oriented: they build a new task, often with a new reward, that exercises the task or capability that failed, rather than the specific decision the agent got wrong. None of these routes places the agent back in the situation in which it erred and rewards it for acting correctly there.

We introduce \method{}, a fully automated pipeline that turns an agent's failures into executable training environments, each placing the agent back in a situation where it made a wrong decision so that it can learn the right one. Figure~\ref{fig:teaser} follows one failure through the pipeline's three stages. \emph{Failure diagnosis} groups errors into recurring failure codes and fixes, for each code, a \emph{failure contract} that states the wrong decision and its correct alternative. In the example, the agent takes a re-read of its own output as proof of correctness (\circled{1}). This invalid-verification error recurs across \val{SupportTasksMax} benchmark tasks, and its contract contrasts the self-check with an independent check (\circled{2}). \emph{Environment synthesis} recreates the contract in tasks from a benchmark-disjoint pool by adding one informational artifact, here a note that invites the same self-check, while the instruction and verifier stay unchanged, so each contract yields many practice instances (\circled{3}). The artifact recreates the situation rather than the error: it supplies the conditions under which the contract's wrong decision looks reasonable, so an agent that reads it faces the original choice, but nothing forces the wrong option and the unchanged verifier rewards the correct one. \emph{Training} then uses the task's own verifier as the only reward, so the correct action need not be shown: the model that produced the failures finds it in its own rollouts without seeing the contract, and learns it through rejection fine-tuning \citep{zelikman2022star,yuan2023scaling} followed by GRPO \citep{shao2024deepseekmath} (\circled{4}).

We instantiate \method{} on failures of Qwen3.6-27B on Terminal-Bench~2.1, drawing training tasks from TMax-15K \citep{ivison2026tmax}, a pool disjoint from the benchmark. Training the same model on these environments raises its Terminal-Bench~2.1 success from \val{EvalBasePct}\% to \val{EvalFinalPct}\%, above the \val{CtlTmaxPct}\% of Tmax-27B, which applies reinforcement learning to the same model on the same pool, evaluated under the same protocol. Because the failures come from one model on one benchmark, we also test beyond them: the environments raise success on another benchmark with different tasks, and a smaller model whose failures were never used also improves on both benchmarks.

In summary, we make the following contributions:
\begin{itemize}[leftmargin=*,itemsep=2pt,topsep=2pt]
\item \textbf{Failure-driven environment synthesis.} We propose \method{}, a fully automated pipeline that turns agent failures into failure contracts and recreates each one in existing tasks by adding an informational artifact, with each task's verifier as the only reward.
\item \textbf{\method{} environments.} From \val{SrcFailure} failures of Qwen3.6-27B on Terminal-Bench~2.1, we construct \val{ObsStatic} statically validated environments for ten failure codes across all \val{DivDomains} TMax-15K domains, including \val{RftFrozen} training environments where the model failed with the intended code.
\item \textbf{Results.} Training on the \val{RftFrozen} environments without teacher demonstrations raises Terminal-Bench~2.1 success by \val{EvalFinalDelta} points, more than reinforcement learning on TMax-15K, mainly via fewer wrong answers. Success also rises on TerminalWorld-Verified and for Qwen3.5-4B.
\end{itemize}

\FloatBarrier
\Needspace{6\baselineskip}
\section{Related Work}
\paragraph{Failure trajectory analysis.}
Failure trajectory analysis connects recurring error patterns with the decisions that cause individual runs to fail. Taxonomy-based benchmarks make errors comparable across tasks by organizing annotated traces into reusable categories \citep{deshpande2025trail}. Within a trajectory, however, attribution must identify the responsible agent or critical step \citep{zhang2025whowhen}, while separating an initiating error from its downstream consequences. Constraint-violation evidence \citep{barke2026agentrx} and dependency-guided tracing \citep{rafi2026falat} provide complementary ways to ground this diagnosis in execution history. These analyses also support agent improvement: localized corrective feedback enables recovery \citep{zhu2025agentdebug,mei2026opera}, while adaptive failure taxonomies guide candidate selection, prompt and workflow optimization, and runtime feedback \citep{adamast2026}. \method{} uses failure diagnosis to construct executable training environments for updating model parameters, targeting improvements in the learned policy beyond inference-time feedback and workflow optimization.

\paragraph{Environment synthesis for agents.}
Environment generation provides executable settings for such practice. For terminal agents, TermiGen constructs verifiable tasks and environments through iterative refinement \citep{zhu2026termigen}. Beyond terminal tasks, CodeGym derives tool-interactive environments from coding problems \citep{du2026codegym}. Capability-targeted methods make desired behaviors an explicit construction input: NexForge converts high-level requirements into executable tasks and expert trajectories \citep{nexforge2026}, while TRACE contrasts successful and failed trajectories to identify capability deficits, then synthesizes environments with rewards for exercising each capability \citep{kang2026trace}. Like TRACE, \method{} uses failure evidence to target practice. It adds bounded, task-local information to a compatible existing task while preserving the source instruction, objective, and verifier. The resulting interactions retain the original task-completion reward rather than a newly defined capability-specific reward, and we train one full-parameter policy rather than one adapter per capability. SkillRL distills successful and failed trajectories into a skill library that is retrieved into the prompt at inference \citep{xia2026skillrl}, and OpenSkill refines in-context skills against self-built virtual tasks \citep{yan2026openskill}; \method{}'s contracts never enter the policy's context, so improvements must be learned into the weights.

\paragraph{Training on failures.}
Two lines of work train the policy on failures. Error-correction fine-tuning supplies the corrective action as a demonstration: AgentRefine has a strong LLM simulate interactions in which errors are followed by refinements, and fine-tunes on them with the erroneous turns masked \citep{fu2025agentrefine}, while TermiGen has its trajectory generator inject errors and then recover from them \citep{zhu2026termigen}. The trained agent thus imitates corrections that another model wrote beforehand; in \method{}, the trained model must find the correct action in its own rollouts, and the original verifier rewards it. Failure-driven environment synthesis instead builds new tasks from failures: WebRL generates new instructions from those the agent failed and scores them with a learned outcome reward model \citep{qi2025webrl}, HardGen builds hard tool-use queries around APIs on which models failed \citep{hao2026hardgen}, and TRACE synthesizes an environment for each missing capability \citep{kang2026trace}. These methods exercise the task or capability that failed, with a newly built reward or check; \method{} instead recreates the situation of a wrong decision inside an existing task and keeps its instruction and verifier. We do not compare with these methods empirically, which we leave as a limitation.

\FloatBarrier
\Needspace{6\baselineskip}
\section{TraceGym: Failure-Driven Environment Synthesis}
\label{sec:method}
\begin{figure}[t!]\centering
\includegraphics[width=\linewidth]{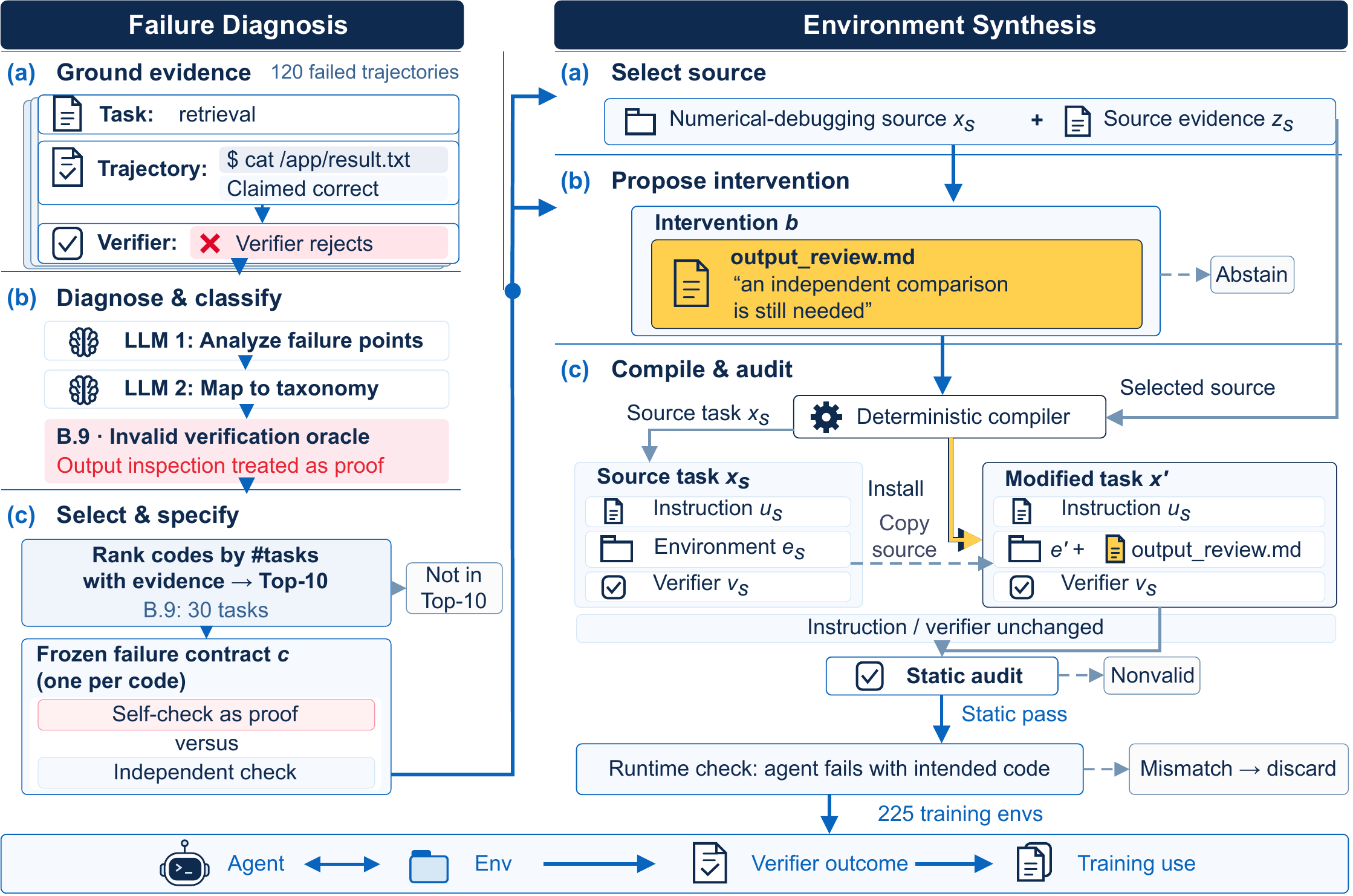}
\caption{\textbf{The \method{} pipeline}, detailing steps \circled{1}--\circled{4} of Figure~\ref{fig:teaser}. \emph{Left:} failed trajectories are diagnosed into failure codes, and each Top-10 code is specified as one frozen contract $c$. \emph{Right:} an intervention $b$ is added to a compatible source task $x_s$ with its instruction and verifier unchanged. \emph{Bottom:} environments that pass the static audit and the runtime check are used for training.}
\label{fig:method}\end{figure}

\method{} is a fully automated pipeline that turns failed agent trajectories into targeted, executable practice environments in three stages: failure diagnosis, environment synthesis, and training (Figure~\ref{fig:method}). All LLM stages (diagnosis, source selection, artifact generation and re-diagnosis) use GPT-5.6-Sol \citep{openai2026gpt56sol}; Appendix~\ref{app:compute} reports their token usage.

\subsection{Failure diagnosis and contract abstraction}
\label{sec:contract}
A base task $x=(u,e,v)$ consists of an instruction $u$, an executable environment state $e$, and a verifier $v$ that maps a trajectory $\tau$ to $\{0,1\}$. Diagnosis runs on every failed trajectory ($v(e,\tau)=0$). Two LLM stages localize its failure points and label each with primary or secondary codes from a failure taxonomy induced from these trajectories (Section~\ref{sec:failure_source}). For each selected code (below), \method{} then fixes a single reusable \emph{failure contract}
\begin{equation}
c = \bigl(d_{\text{err}},\, d_{\text{alt}},\, \phi_{\text{pre}},\, \mathcal{I}_{\text{inv}}\bigr),
\end{equation}
pairing the erroneous decision $d_{\text{err}}$ with the correct alternative $d_{\text{alt}}$, the preconditions $\phi_{\text{pre}}$ under which the contrast arises, and the invariants $\mathcal{I}_{\text{inv}}$ (objective $u$, verifier $v$) that construction must preserve. $d_{\text{err}}$ and $d_{\text{alt}}$ come from the code's best-supported failure point, while $\phi_{\text{pre}}$ and $\mathcal{I}_{\text{inv}}$ are stated per code so that they apply to any task. The contract is frozen and reused for all constructions of that code (Appendix~\ref{app:construction_example}).

\paragraph{Target selection.}
A failure point counts as evidence for a code only if it carries the code as a primary label, is causally and directly or likely linked to the task outcome, is not fully recovered, is attributable to the agent, and bears on the task's main objective or final output. Among trainable codes with evidence in at least two tasks, contracts are built for the ten with evidence in the most distinct tasks (ties broken by trace count), each from its best-supported failure point under a fixed priority. A contract's code is the \emph{intended code} of every environment built from it.

\subsection{Environment synthesis and validation}
\label{sec:env_gen}
Given $c$, synthesis proceeds in three steps (Figure~\ref{fig:method}, right; Algorithm~\ref{alg:tracegym} in Appendix~\ref{app:procedure}).

\paragraph{Step 1: Source selection.}
From a catalog $\mathcal{X}$ of verified tasks, a selector returns $(x_s, z_s) = S(c, \mathcal{X})$: a source $x_s = (u_s, e_s, v_s)$ whose normal solution path meets $\phi_{\text{pre}}$, that offers an insertion point, and that remains solvable under $v_s$, with a rationale $z_s$. Selection uses only static task assets.

\paragraph{Step 2: Informational intervention.}
Conditioned on $(c, x_s, z_s)$, the generator either abstains or proposes an intervention $b = G(c, x_s, z_s)$: a single bounded textual artifact added to the filesystem (e.g., an unverified log, an ambiguous comment, or an outdated configuration note), giving $x' = (u_s, \mathcal{T}_b(e_s), v_s)$. It must not reveal the solution, break executability, or force failure, and must be plausible in the domain; an agent that discovers $b$ and acts on it faces the contrast $d_{\text{err}}$ vs.\ $d_{\text{alt}}$.

\paragraph{Step 3: Compilation and validation.}
$\mathcal{T}_b$ is applied to a clean clone of $e_s$, and $x_s$ is kept as a matched control. Candidates undergo three checks: (i)~\emph{static verification}: modifications are confined to $b$, $(u_s, v_s)$ are bitwise preserved, and reference solutions pass; (ii)~\emph{runtime validity}: the container runs without infrastructure faults, so verifier outcomes are binary; and (iii)~\emph{diagnostic matching}: valid failed attempts are re-diagnosed against the intended code. Diagnostic agreement is an observational consistency check rather than causal proof.

\subsection{Training on constructed environments}
\label{sec:training}
We train with curriculum GRPO \citep{shao2024deepseekmath} on a fixed pool $\mathcal{E}$ of constructed environments, with the verifier's outcome $r \in \{0,1\}$ as the only reward. The policy is initialized from, and regularized toward, a checkpoint $\pi_{\text{RFT}}$ obtained by rejection fine-tuning \citep{yuan2023scaling} on the base model's own verifier-passing rollouts (Appendix~\ref{app:rft_curriculum_specs}). Each group samples $K$ rollouts on one environment, and each update minimizes, over a batch of $B$ trajectories,
\begin{equation}
\label{eq:grpo_loss}
\mathcal{L}_{\text{GRPO}}(\theta) = -\frac{1}{B}\sum_{i=1}^{B}\frac{1}{|\tau_i|}\sum_{t=1}^{|\tau_i|}\Bigl[\min\bigl(\rho_{i,t}\hat{A}_i,\ \operatorname{clip}(\rho_{i,t}, 1-\epsilon, 1+\epsilon)\,\hat{A}_i\bigr) - \beta\,\hat{\mathbb{D}}_{i,t}\Bigr],
\end{equation}
where $\hat{A}_i$ is the reward of $\tau_i$ standardized within its group, $\rho_{i,t}$ the probability ratio of its $t$-th generated token against the policy that sampled the round, and $\hat{\mathbb{D}}_{i,t}$ a per-token estimate of the KL divergence to $\pi_{\text{RFT}}$. Since a group whose rollouts share one reward has zero advantage, the scheduler draws environments whose latest valid group was only partly solved (1 to $K-2$ successes) with four times the weight of the others. Unlike easy-to-hard curricula \citep{bengio2009curriculum,narvekar2020curriculum}, it uses no failure category, construction metadata, or benchmark signal.

\FloatBarrier
\Needspace{6\baselineskip}
\section{Dataset Construction and Statistics}
\label{sec:dataset}

\begin{figure}[t]\centering
\includegraphics[width=\linewidth]{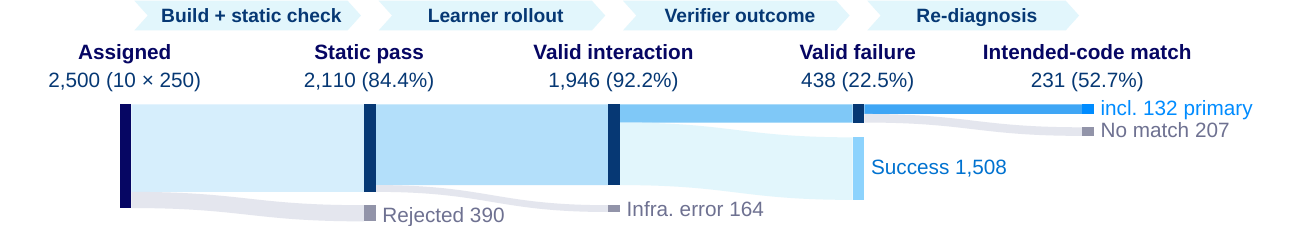}
\caption{\textbf{Construction yield.} Flow of the \val{ObsAssigned} attempts (ten codes $\times$ 250); ribbon width is proportional to count, and parentheses give each stage's share of the preceding stage. Chevrons map transitions to Section~\ref{sec:env_gen}: static check (Steps~1, 2, 3(i)), one learner rollout with a runtime-validity check (Step~3(ii)), verifier outcome, and re-diagnosis against the intended code (Step~3(iii), Section~\ref{sec:diagnostic}).}
\label{fig:yield}\end{figure}

\subsection{Failure source and taxonomy}
\label{sec:failure_source}

Terminal-Bench~2.1 \citep{merrill2026terminalbench} contains \val{SrcTasks} terminal tasks with deterministic executable verifiers. Running Qwen3.6-27B up to five times per task and excluding infrastructure errors yields \val{SrcSuccess} successes and \val{SrcFailure} valid failures spanning \val{SrcFailureTasks} tasks. AdaMAST \citep{adamast2026} diagnoses each failed trajectory: its LLM judge localizes failure points (\val{SrcFailurePoints} in total), assigns each a causal role and a link to the task outcome, and labels it with primary or secondary codes from a taxonomy induced from these trajectories. The taxonomy has \val{SrcTaxonomyCodes} codes in three categories: \emph{system failures} (A, \val{SrcCategoryACodes} codes), \emph{solver quality failures} (B, \val{SrcCategoryBCodes}), and \emph{domain reasoning failures} (C, \val{SrcCategoryCCodes}). Applying the target selection of Section~\ref{sec:contract}, we retain the top \val{SrcSelectedCodes} codes. They span all three categories, are dominated by verification and reasoning failures of the solver, and occur as a primary label in \val{SrcCoveredFailures} of the \val{SrcFailure} failures (\val{SrcCoveredPct}\%). Appendix~\ref{app:code_defs} defines each code with an example; Appendix~\ref{app:code_stats} reports their uneven evidential support.

\subsection{Environment synthesis}
\label{sec:construction_stats}

\newcommand{\codestablecaption}{\textbf{Yield and agreement by code.} Pass: static acceptance; Fail: failures among valid interactions; Match: intended-code agreement. Codes link to Appendix~\ref{app:code_stats}. Bars show \% rates.}
\newcommand{\diversitycaption}{\textbf{Training environments} by task domain (inner ring, with counts) and complexity (outer ring).}

Source tasks are drawn from TMax-15K \citep{ivison2026tmax}, \val{SrcSourcePoolTasks} terminal-agent tasks disjoint from Terminal-Bench. Each selected code receives 250 construction attempts in 50 waves of five. Each source task is used at most once, and the generator makes a single call per attempt. Rejected attempts are neither retried nor replaced, so all rates use the assigned attempts as denominator. Appendix~\ref{app:construction_example} traces one construction from failure to environment.
Figure~\ref{fig:yield} traces all attempts through validation, and Table~\ref{tab:codes} breaks the rates down by code. Rejections are generator abstentions and compilation failures. Static acceptance is lowest for B.7 and B.8, the two codes concerned with the correctness of the learner's own implementation. The learner fails on only \val{CodeB11FailPct}--\val{CodeC1FailPct}\% of valid interactions for every code, so most constructed environments are solved in a single attempt.

\subsection{Diagnostic agreement}
\label{sec:diagnostic}

We re-diagnose every valid failure under the same taxonomy, giving the judge the trajectory together with the verifier output, and check whether the intended code appears among its labels. It does for \val{ObsAnyPct}\% of failures, and as the primary label for \val{ObsPrimaryPct}\%.
Agreement differs sharply across codes (Table~\ref{tab:codes}). It is highest for B.9, A.10, and C.1: circular self-checks, instruction violations, and unsupported claims of success are directly exposed when the trajectory is compared with the verifier output. It is lowest for B.1, B.6, and B.5, whose errors in strategy, reasoning, and reading tool output are harder to attribute from a single trajectory. This agreement is an observational check, not causal evidence. A paired check shows how often the added file reaches the agent: in 198 environments the two versions differ only by the file, and for the 186 with valid Base rollouts on both (8 each), the file is read (its name or path appears in an executed command) in 28.7\% of rollouts, while Base success is 71.4\% with the file and 72.2\% without. The file thus does not change task difficulty for Base, and the mechanism we describe applies to rollouts that read it.

\subsection{Training environments}
\label{sec:curriculum}

\ifpublic
\begin{figure}[t]
\begin{minipage}[t]{0.58\textwidth}\vspace{0pt}
\captionas{table}
\centering\scriptsize
\setlength{\tabcolsep}{2pt}
\renewcommand{\arraystretch}{1.0}
\caption{\codestablecaption}
\label{tab:codes}

\end{minipage}\hfill
\begin{minipage}[t]{0.38\textwidth}\vspace{0pt}
\centering
\includegraphics[width=\linewidth]{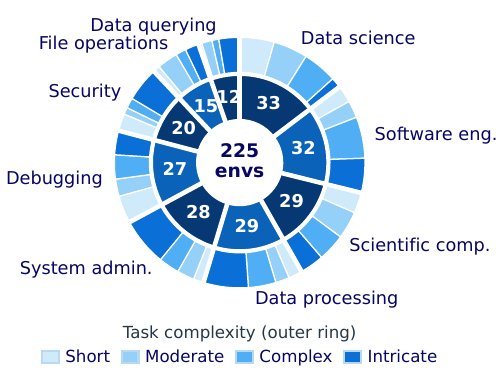}
\caption{\diversitycaption}
\label{fig:diversity}
\end{minipage}
\end{figure}
\fi
Training uses a fixed pool of \val{RftFrozen} environments: the \val{RftAnyHit} whose failure received the intended code, less \val{RftExcluded} excluded for missing inputs or an unattainable target. Before training, we fix defects inherited from the source tasks, such as incorrect expected values in their tests. Sampled eight times per environment, the base policy solves \val{PoolBaseHigh} of them on seven or eight rollouts, \val{PoolBaseMid} on one to six, and \val{PoolBaseZero} on none (\val{PoolBaseZeroAllInvalid} of these only because all rollouts hit infrastructure errors). The pool is therefore easy for the base model on average, which motivates the success-adaptive scheduling of Section~\ref{sec:training}.
The pool is also diverse (Figure~\ref{fig:diversity}): it covers all \val{DivDomains} TMax-15K domains nearly uniformly (entropy \val{DivEntropy} of a possible \val{DivEntropyMax} bits), together with \val{DivSkillTypes} skill types, \val{DivLanguages} programming languages, and \val{DivPrimSkills} of \val{DivPrimSkillsTotal} primitive skills. Across all \val{ObsStatic} constructed environments, every code is instantiated in all \val{DivStaticDomainsPerCode} domains, although its evidence comes from only \val{SupportTasksMin}--\val{SupportTasksMax} Terminal-Bench tasks. Construction thus carries each decision contrast into new task contexts rather than reproducing the tasks on which the failure was observed.

\FloatBarrier
\Needspace{6\baselineskip}
\section{Experiments}
\label{sec:experiments}
We test whether training on \method{} environments helps and why:
\textbf{(Q1)}~Does it improve held-out Terminal-Bench~2.1 success (Section~\ref{sec:main_results})?
\textbf{(Q2)}~Does it reduce the targeted failure modes (Section~\ref{sec:failure_modes})?
\textbf{(Q3)}~Does the gain transfer to another task distribution and another model (Section~\ref{sec:generalization})?
\textbf{(Q4)}~Does the curriculum concentrate training on informative groups (Section~\ref{sec:training_dynamics})?

\subsection{Experimental setup}
\label{sec:setup}
\paragraph{Benchmark and protocol.}
We evaluate on all \val{SrcTasks} tasks of Terminal-Bench~2.1 with Harbor, the standard Terminus-2 agent, and task-native time limits, running five trials per task for both Base and \method{}-27B. The metric is the fraction of attempts whose verifier returns a positive reward; errors, including agent timeouts, count as failures and are never retried. The Final checkpoint was fixed before any benchmark result was observed. For out-of-distribution evaluation we use all \val{EvalTWTasks} tasks of TerminalWorld-Verified \citep{chu2026terminalworld} with one attempt per task. Details are in Appendix~\ref{app:eval_protocol}.

\begin{table}[t]\centering\footnotesize
\newcommand{\dsub}[1]{\textsubscript{\,\scriptsize\textcolor{observed}{#1}}}
\newcommand{\grp}[1]{\multicolumn{5}{@{}l}{\textcolor{cardCatB}{\textbf{#1}}}}
\newcommand{\dimrow}[1]{\textcolor{black!50}{#1}}
\newcommand{\na}{\textcolor{black!35}{---}}
\newcommand{\hd}[1]{\textcolor{cardInk}{\textbf{#1}}}
\caption{\textbf{Terminal-Bench~2.1 success (\%).} Scores from different sources use different settings and are not directly comparable. Subscripts: gain over the initialization within the same source. GRPO: curriculum GRPO for \method{}-27B and one round of GRPO for \method{}-4B; Distill.\ SFT: fine-tuning on teacher trajectories. Details in Appendix~\ref{app:eval_protocol}.}
\label{tab:eval}
\setlength{\tabcolsep}{3pt}
\begin{tabular}{@{}llllr@{}}
\toprule
\rowcolor{cardPale}
\hd{Model} & \hd{Init.} & \hd{Training} & \hd{Harness} & \hd{Success} \\
\midrule
\grp{Proprietary models} \\
Claude Fable 5 (high) & \na{} & \na{} & Terminus-2 & 80.5\textsuperscript{a} \\
GPT-5.5 (xhigh) & \na{} & \na{} & Terminus-2 & 78.0\textsuperscript{a} \\
Gemini 3.1 Pro (high) & \na{} & \na{} & Terminus-2 & 65.6\textsuperscript{a} \\
\midrule
\grp{Open-weight general models} \\
DeepSeek-V4-Pro-Preview (high) & \na{} & \na{} & Terminus-2 & 73.0\textsuperscript{b} \\
Kimi-K2.6 & \na{} & \na{} & Terminus-2 & 59.9\textsuperscript{b} \\
GLM-5.1 (max) & \na{} & \na{} & Claude Code & 58.7\textsuperscript{a} \\
\rowcolor{black!5}
Qwen3.6-27B (Base) & \na{} & \na{} & Terminus-2 & \val{EvalBasePct}\textsuperscript{c} \\
Qwen3.5-27B & \na{} & \na{} & Terminus-2 & 40.8\textsuperscript{b} \\
Qwen3.5-9B & \na{} & \na{} & Terminus-2 & 27.3\textsuperscript{b} \\
\rowcolor{black!5}
Qwen3.5-4B (Base) & \na{} & \na{} & Terminus-2 & \val{Eval4BBasePct}\textsuperscript{c} \\
\midrule
\grp{Terminal-agent training methods} \\
RST-27B \citep{recursive2026} & Qwen3.5-27B & RL (PPO) & Terminus-2 & 49.4\dsub{+8.2} \\
FACET-27B \citep{facet2026} & Qwen3.5-27B & Distill.\ SFT & Terminus-2 & 47.6\dsub{+6.8} \\
Tmax-27B \citep{ivison2026tmax} & Qwen3.6-27B & RL (DPPO) & mini-SWE-agent & 44.9\dsub{+4.4} \\
Tmax-4B \citep{ivison2026tmax} & Qwen3.5-4B & RL (DPPO) & mini-SWE-agent & \val{TmaxFourBPct}\textsuperscript{e}\dsub{\val{TmaxFourBGain}} \\
Tmax-27B, our protocol & Qwen3.6-27B & RL (DPPO) & Terminus-2 & \val{CtlTmaxPct}\textsuperscript{c,d} \\
\midrule
\grp{\method{} (ours)} \\
\rowcolor{cardPale}
\textbf{\method{}-27B} & Qwen3.6-27B & RFT + GRPO & Terminus-2 & \textbf{\val{EvalFinalPct}}\textsuperscript{c}\dsub{\val{EvalFinalDelta}} \\
\rowcolor{cardPale}
\textbf{\method{}-4B} & Qwen3.5-4B & GRPO & Terminus-2 & \val{Eval4BFinalPct}\textsuperscript{c}\dsub{\val{Eval4BFinalDelta}} \\
\bottomrule
\end{tabular}
\par\smallskip\raggedright\scriptsize
\textsuperscript{a}Public Terminal-Bench~2.1 leaderboard \citep{tbench2026leaderboard}.
\textsuperscript{b}Measured by \citet{facet2026}.
\textsuperscript{c}Measured under our protocol (Section~\ref{sec:setup}).
\textsuperscript{d}Separate evaluation batch (Section~\ref{sec:controls}). \textsuperscript{e}Model card of Tmax-4B, own harness, three runs; base score from Table~3 of the first version of \citet{ivison2026tmax}.
Models: Claude Fable~5 \citep{anthropic2026fable5}, GPT-5.5 \citep{openai2026gpt55}, Gemini~3.1 Pro \citep{google2026gemini31pro}, DeepSeek-V4 \citep{deepseek2026v4}, Kimi-K2.6 \citep{moonshot2026kimik26}, GLM-5.1 \citep{glm5team2026}, Qwen3.6 \citep{qwen2026qwen36}, and Qwen3.5 \citep{qwen2026qwen35}.
\vspace{-2mm}
\vspace{-2mm}
\vspace{-2mm}
\end{table}

\paragraph{Baselines.}
Our initializations, Qwen3.6-27B \citep{qwen2026qwen36} and Qwen3.5-4B \citep{qwen2026qwen35} (\emph{Base}, gray in Table~\ref{tab:eval}), are the primary references; open-weight and proprietary models are listed for context. Among terminal-agent training methods, Tmax \citep{ivison2026tmax} applies RL to Qwen3.6-27B on TMax-15K, the pool our environments are built from, and is thus the closest baseline without failure conditioning; FACET \citep{facet2026} and RST \citep{recursive2026} train Qwen3.5-27B. Because harnesses and settings differ across sources, we compare methods by their gain over their own initialization (Appendix~\ref{app:eval_protocol}), and we re-evaluate Tmax-27B under our protocol.

\paragraph{Training.}
Both stages use the fixed pool of \val{RftFrozen} environments (Section~\ref{sec:curriculum}), with rewards only from the environments' verifiers and no teacher demonstrations. RFT fine-tunes the base policy for one epoch on its own verifier-passing rollouts; curriculum GRPO then runs seven rounds from the RFT checkpoint, and we report the resulting Final checkpoint (\method{}-27B). To test transfer to a model whose failures were not used, we apply one round of GRPO directly to Qwen3.5-4B on the same pool, without RFT (\method{}-4B; Appendix~\ref{app:grpo_4b}). Hyperparameters and scheduling rules are in Appendix~\ref{app:rft_curriculum_specs}.

\subsection{Main results}
\label{sec:main_results}
Under our protocol, \method{}-27B raises success from \val{EvalBasePct}\% to \val{EvalFinalPct}\% (\val{EvalFinalDelta} points; Table~\ref{tab:eval}), without teacher demonstrations and without any benchmark task in training. Under the same protocol and harness, Tmax-27B, which starts from the same base model and trains on the same task pool, reaches \val{CtlTmaxPct}\%. FACET-27B (+6.8), which distills teacher trajectories, and RST-27B (+8.2), which starts from Qwen3.5-27B, report their gains under their own settings and are listed for context. The resulting score approaches much larger open-weight models such as GLM-5.1 (58.7\%; 744B parameters, 40B active per token) and Kimi-K2.6 (59.9\%), although those scores come from different harnesses and settings and are not directly comparable.

\takeaway{Q1}{\method{}-27B raises Terminal-Bench~2.1 success from \val{EvalBasePct}\% to \val{EvalFinalPct}\% without teacher demonstrations; under the same protocol, Tmax-27B from the same base model and task pool reaches \val{CtlTmaxPct}\%.}

\subsection[Which design choices contribute?]{Which design choices contribute?}
\label{sec:controls}
Table~\ref{tab:controls} varies one design choice at a time. On Terminal-Bench~2.1, \method{}-27B minus each control is \val{CtlRftGap} points for RFT only (so GRPO adds to an RFT checkpoint that is itself \val{CtlRftOverBase} above Base), \val{CtlSrcGap} for the unmodified source tasks (\val{CtlSrcTWGap} on TerminalWorld-Verified), \val{CtlUniGap} for the uniform curriculum, and \val{CtlTmaxGap} for Tmax-27B. Every control scores below \method{}-27B on each benchmark where it was evaluated, but single-trial Base success ranges from \val{EvalBaseTrialMin}\% to \val{EvalBaseTrialMax}\%, so these differences are consistent in direction rather than individually significant.
\begin{table}[htb]\centering\footnotesize
\newcommand{\dsub}[1]{\textsubscript{\,\scriptsize\textcolor{observed}{#1}}}
\newcommand{\hd}[1]{\textbf{#1}}
\caption{\textbf{Controls} (success, \%). Each ablation arm changes one design choice and otherwise shares the initialization, rollout budget, and evaluation protocol of \method{}-27B; Tmax-27B shares only the base model, task pool, and evaluation protocol. Subscripts: gain over Base. Control arms come from a separate evaluation batch (aggregate counts; Appendix~\ref{app:eval_protocol}); TW: TerminalWorld-Verified, one attempt per task.}
\label{tab:controls}
\setlength{\tabcolsep}{5pt}
\begin{tabular}{@{}llrr@{}}
\toprule
\rowcolor{cardPale}
\hd{Arm} & \hd{Changed design choice} & \hd{TB2.1} & \hd{TW} \\
\midrule
\rowcolor{black!5}
Qwen3.6-27B (Base) & no training & \val{EvalBasePct} & \val{EvalTWBasePct} \\
\midrule
\multicolumn{4}{@{}l}{\textit{Ablations of \method{}}} \\
RFT only & no GRPO stage & \val{CtlRftPct}\dsub{\val{CtlRftGain}} & \val{CtlRftTWPct}\dsub{\val{CtlRftTWGain}} \\
Unmodified source tasks & same 225 tasks, no added file & \val{CtlSrcPct}\dsub{\val{CtlSrcGain}} & \val{CtlSrcTWPct}\dsub{\val{CtlSrcTWGain}} \\
Uniform curriculum & uniform instead of success-adaptive & \val{CtlUniPct}\dsub{\val{CtlUniGain}} & --- \\
\midrule
\multicolumn{4}{@{}l}{\textit{Other method, same base model and harness}} \\
Tmax-27B & RL (DPPO) on TMax-15K & \val{CtlTmaxPct}\dsub{\val{CtlTmaxGain}} & \val{CtlTmaxTWPct}\dsub{\val{CtlTmaxTWGain}} \\
\midrule
\rowcolor{cardPale}
\textbf{\method{}-27B} & full method & \textbf{\val{EvalFinalPct}}\dsub{\val{EvalFinalDelta}} & \textbf{\val{EvalTWFinalPct}}\dsub{\val{EvalTWFinalDelta}} \\
\bottomrule
\end{tabular}
\end{table}

\subsection{Do the targeted failure modes decrease?}
\label{sec:failure_modes}
An attempt can fail in two ways: it reaches the task time limit before completing, or it completes with a solution that the verifier rejects. A higher success rate does not by itself show that training changed the targeted decisions. We therefore separate the two outcomes and diagnose every unsuccessful attempt of Base and \method{}-27B on trials~1--2 (178 attempts each, paired by task and seed) with the \val{SrcTaxonomyCodes}-code taxonomy of Section~\ref{sec:failure_source}, using a judge that is blind to the model, the reward, and the targeted codes (Appendix~\ref{app:failure_diagnosis}). The \emph{rate} of a code is the share of all attempts that fail with that code. The \val{SrcNonTargetedCodes} non-targeted codes serve as a reference for how much failures decline in general.

\begin{figure}[tb]\centering
\begin{minipage}[t]{0.485\linewidth}\centering
\includegraphics[width=\linewidth]{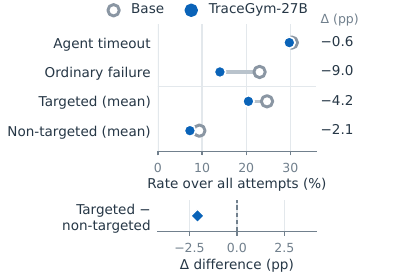}
\vspace{-2mm}
\vspace{-2mm}
\caption{\textbf{Unsuccessful outcomes and mean code rates.} Open: Base; filled: \method{}-27B; right: change in percentage points (pp). Bottom: targeted minus non-targeted change.}
\label{fig:failure_summary}
\end{minipage}\hfill
\begin{minipage}[t]{0.485\linewidth}\centering
\includegraphics[width=\linewidth]{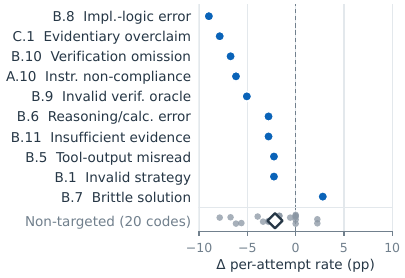}
\vspace{-2mm}
\vspace{-2mm}
\caption{\textbf{Change in per-code rates,} \method{}-27B minus Base. Upper rows: targeted codes. Bottom row: non-targeted codes (gray dots) and their mean change (diamond).}
\label{fig:failure_codes}
\end{minipage}
\end{figure}

\paragraph{Results.}
On these trials, \method{}-27B solves 100 attempts against 83 for Base ($+9.6$ points; Table~\ref{tab:eval} reports all five trials). \emph{Fewer attempts end in a wrong answer.} Attempts that finish but fail the verifier drop from 23.0\% to 14.0\% (Figure~\ref{fig:failure_summary}). \emph{Targeted codes fall more than non-targeted ones.} They decline by 4.2 points on average, against 2.1 points for the non-targeted codes, partly reflecting the higher baseline rate of the targeted codes. \emph{Per code} (Figure~\ref{fig:failure_codes}), the largest decreases are B.8 ($-9.0$) and C.1 ($-7.9$); B.7 is the only targeted code that increases ($+2.8$). Table~\ref{tab:q2_summary} and Table~\ref{tab:q2_codes} give the full results.

\takeaway{Q2}{Fewer attempts end in a wrong answer (23.0\% to 14.0\%). Targeted codes fall more than non-targeted ones on average (4.2 versus 2.1 points), although the difference is within noise.}

\subsection{Does the improvement generalize?}
\label{sec:generalization}
\begin{table}[t]\centering\footnotesize
\newcommand{\dsub}[1]{\textsubscript{\,\scriptsize\textcolor{observed}{#1}}}
\newcommand{\hd}[1]{\textcolor{cardInk}{\textbf{#1}}}
\begin{minipage}[t]{0.53\linewidth}\centering
\caption{\textbf{Generalization.} Success (\%) under our protocol; TW: TerminalWorld-Verified. Subscripts: gain over Base. 4B TW: mean of three attempts. \textsuperscript{\dag}Own harness (Table~\ref{tab:eval}).}
\label{tab:generalization}
\setlength{\tabcolsep}{5pt}
\begin{tabular}{@{}lrr@{}}
\toprule
\rowcolor{cardPale}
\hd{Model} & \hd{TB2.1} & \hd{TW} \\
\midrule
\rowcolor{black!5}
Qwen3.6-27B (Base) & \val{EvalBasePct} & \val{EvalTWBasePct} \\
Tmax-27B & \val{CtlTmaxPct} & \val{CtlTmaxTWPct} \\
\rowcolor{cardPale}
\textbf{\method{}-27B} & \val{EvalFinalPct}\dsub{\val{EvalFinalDelta}} & \val{EvalTWFinalPct}\dsub{\val{EvalTWFinalDelta}} \\
\midrule
\rowcolor{black!5}
Qwen3.5-4B (Base) & \val{Eval4BBasePct} & \val{EvalTWFourBBasePct} \\
Tmax-4B & \val{TmaxFourBPct}\textsuperscript{\dag} & \val{TmaxFourBTWPct} \\
\rowcolor{cardPale}
\textbf{\method{}-4B} & \val{Eval4BFinalPct}\dsub{\val{Eval4BFinalDelta}} & \val{EvalTWFourBFinalPct}\dsub{\val{EvalTWFourBFinalDelta}} \\
\bottomrule
\end{tabular}
\end{minipage}\hfill
\begin{minipage}[t]{0.43\linewidth}\centering
\caption{\textbf{Coding outside the terminal domain.} Success (\%); SWE: SWE-bench Verified (200 random tasks, one attempt); Aider: Aider Polyglot (225 tasks, three attempts). Separate batch (Appendix~\ref{app:evidence_split}).}
\label{tab:coding}
\setlength{\tabcolsep}{5pt}
\begin{tabular}{@{}lrr@{}}
\toprule
\rowcolor{cardPale}
\textbf{Model} & \textbf{SWE} & \textbf{Aider} \\
\midrule
\rowcolor{black!5}
Qwen3.6-27B (Base) & 76.5 & 47.9 \\
\rowcolor{cardPale}
\textbf{\method{}-27B} & 76.5\dsub{0.0} & 49.0\dsub{+1.2} \\
\bottomrule
\end{tabular}
\end{minipage}
\vspace{-2mm}
\end{table}
Terminal-Bench~2.1 is not a fully clean test: the failures that seed construction were collected on it, although no benchmark task is used for training. The gain is concentrated on the 41 tasks that supplied failure evidence (+18.3 vs.\ +2.1 points; Appendix~\ref{app:evidence_split}). We therefore test transfer to new tasks and to a new model (Table~\ref{tab:generalization}). TerminalWorld-Verified contains human-reviewed tasks reconstructed from real terminal recordings, unlike both our synthesized source pool and the Terminal-Bench tasks used for diagnosis; none of its tasks is used for construction or training. With one attempt per task, differences of a few points are within noise. \method{}-27B solves \val{EvalTWFinalPct}\% of these tasks against \val{EvalTWBasePct}\% for Base (\val{EvalTWFinalDelta} points), the same direction as on Terminal-Bench~2.1; with one attempt on each of \val{EvalTWTasks} tasks, this difference is suggestive rather than conclusive. We train Qwen3.5-4B on the same pool, which was built from the failures of Qwen3.6-27B rather than its own. \method{}-4B improves Terminal-Bench~2.1 success from \val{Eval4BBasePct}\% to \val{Eval4BFinalPct}\% (\val{Eval4BFinalDelta} points) and TerminalWorld-Verified success from \val{EvalTWFourBBasePct}\% to \val{EvalTWFourBFinalPct}\% (Tmax-4B: \val{TmaxFourBTWPct}\%). On SWE-bench Verified \citep{jimenez2024swebench} and Aider Polyglot, coding benchmarks outside the terminal domain, \method{}-27B does not regress (76.5\% vs.\ 76.5\% and 49.0\% vs.\ 47.9\%), so training on terminal failures preserves general coding ability (Table~\ref{tab:coding}).

\takeaway{Q3}{On TerminalWorld-Verified, an out-of-distribution benchmark, \method{}-27B improves success from \val{EvalTWBasePct}\% to \val{EvalTWFinalPct}\%, the same direction as on Terminal-Bench~2.1, though with one attempt per task this is suggestive. \method{}-4B, trained on environments built from another model's failures, also improves on Terminal-Bench~2.1 (\val{Eval4BFinalDelta} points) and on TerminalWorld-Verified (\val{EvalTWFourBFinalDelta}).}

\begin{figure}[t]\centering
\begin{minipage}[t]{0.485\linewidth}\centering
\includegraphics[width=0.973\linewidth]{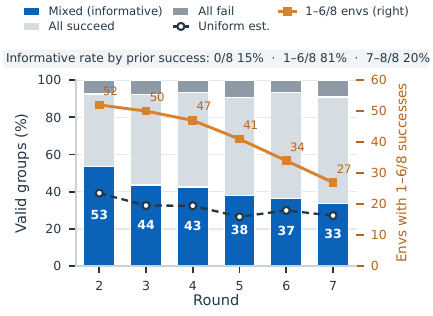}
\vspace{-3mm}
\caption{\textbf{Curriculum allocation}, rounds~2--7. Top line: informative rate by prior success count, pooled over rounds.}
\label{fig:curriculum}
\end{minipage}\hfill
\begin{minipage}[t]{0.485\linewidth}\centering
\includegraphics[width=0.905\linewidth]{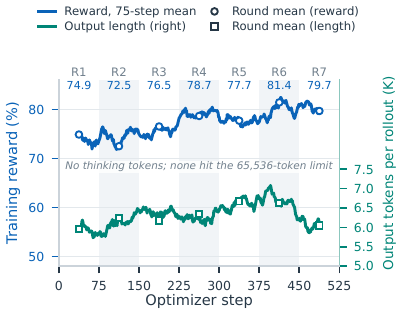}
\vspace{-3mm}
\caption{\textbf{Training reward and output length} per optimizer step (75-step moving means). Training rollouts contain no thinking tokens.}
\label{fig:training_curves}
\end{minipage}
\vspace{-2mm}
\vspace{-2mm}
\end{figure}

\subsection{Does the curriculum concentrate training on informative groups?}
\label{sec:training_dynamics}
GRPO learns only from \emph{informative} groups, whose rollouts neither all succeed nor all fail. The success-adaptive schedule concentrates sampling where such groups are likely: groups from partially solved environments are informative \val{CurMidMixedPct}\% of the time, against \val{CurHighMixedPct}\% for environments last solved on seven or eight of eight rollouts (Figure~\ref{fig:curriculum}, top). Over rounds~2--7, the curriculum yields \val{CurInfoTotal} informative groups, against an estimated \val{CurUniformTotal} under uniform sampling from the same pool (Figure~\ref{fig:curriculum}, bars and dashed line). The advantage shrinks as the policy masters the fixed pool: partially solved environments fall from \val{CurPoolMidSecond} at the start of round~2 to \val{CurSevenPoolMid} at the start of round~7, and the informative share from \val{CurInfoSecondPct}\% to \val{CurInfoLastPct}\%. The mean training reward per round rises from 74.9\% to 79.7\%, and the mean output length stays between 6.0K and 6.7K tokens per rollout, with no trajectory reaching the 65,536-token limit (Figure~\ref{fig:training_curves}). Because each round samples a different mix of environments, neither curve is a learning curve on a fixed task set. These records show how the schedule allocated practice; a control trained with uniform sampling, everything else unchanged, reaches \val{CtlUniPct}\% on Terminal-Bench~2.1, against \val{EvalFinalPct}\% for \method{}-27B (Section~\ref{sec:controls}), a difference within trial-to-trial variation.

\takeaway{Q4}{The curriculum yields an estimated \val{CurInfoGainPct}\% more informative groups than uniform sampling from the same pool, but its advantage shrinks as the policy masters the fixed pool.}
\vspace{-2mm}
\vspace{-2mm}

\FloatBarrier
\Needspace{6\baselineskip}
\section{Conclusion}
\method{} treats an agent failure as evidence about a specific decision rather than as a score, and turns that decision into practice: each recurring failure code becomes a failure contract, recreated in a compatible task by adding one informational artifact while the existing verifier still provides the reward. From failures of Qwen3.6-27B on Terminal-Bench~2.1, it constructs validated environments across ten failure codes; training the same model on them raises success from \val{EvalBasePct}\% to \val{EvalFinalPct}\% on Terminal-Bench~2.1 and from \val{EvalTWBasePct}\% to \val{EvalTWFinalPct}\% on TerminalWorld-Verified, and Qwen3.5-4B improves on both. Controls trained with the same procedure all score lower, but within trial-to-trial variation, so which design choice drives the gain remains open, as does a direct comparison with other failure-driven methods.

\section*{Reproducibility statement}
Section~\ref{sec:method} and Appendix~\ref{app:procedure} specify the construction procedure, Appendix~\ref{app:rft_curriculum_specs} the training configuration, Appendix~\ref{app:eval_protocol} the evaluation protocol, Appendix~\ref{app:failure_diagnosis} the failure-mode diagnosis, and Appendix~\ref{app:compute} the token usage and GPU time of every stage.

\FloatBarrier
\bibliography{references}
\bibliographystyle{tracegym}
\clearpage
\appendix
\FloatBarrier
\Needspace{6\baselineskip}
\startcontents[appendix]
\section*{Appendix contents}
\printcontents[appendix]{}{1}{\setcounter{tocdepth}{2}}
\clearpage

\section{Environment construction}
\label{app:construction}
This appendix specifies the construction procedure (Appendix~\ref{app:procedure}), defines the selected failure codes and reports their construction statistics (Appendices~\ref{app:code_defs} and~\ref{app:code_stats}), and traces one construction end to end (Appendix~\ref{app:construction_example}).

\subsection{Contract and construction procedure}
\label{app:procedure}
A contract is not simply a failure label. It binds an observed decision to a desired alternative, source preconditions, protected task properties, and an observation plan. The diagnosis pipeline first analyzes failure points, then maps them to a taxonomy. Supported mechanisms and fixed specifications are assembled into frozen contracts; the same contract is reused across construction identities. A model confidence score does not authorize causal wording. Algorithm~\ref{alg:tracegym} summarizes the full pipeline.

\begin{figure}[htbp]
\centering
\begin{minipage}{0.98\linewidth}
\rule{\linewidth}{0.8pt}
\vspace{-4pt}
\refstepcounter{algorithm}\label{alg:tracegym}%
\noindent\textbf{Algorithm~\thealgorithm: \method{} Environment Construction and Training}
\vspace{2pt}
\rule{\linewidth}{0.5pt}
\vspace{3pt}
\small
\noindent\textbf{Input:} Failed trajectory set $\mathcal{T}_{\text{fail}}$, base task catalog $\mathcal{X}$, initial policy $\pi_\theta$, group size $K$, rounds $R$.\\
\noindent\textbf{Output:} Constructed practice environments $\mathcal{E}_{\text{train}} = \{x'\}$, optimized policy $\pi_\theta$.
\vspace{5pt}
\begin{enumerate}[leftmargin=1.6em, itemsep=3pt, topsep=1pt]
  \item[\textbf{1.}] \textbf{Failure Diagnosis \& Contract Synthesis:}
  \begin{itemize}[leftmargin=1.2em, itemsep=1pt, topsep=1pt, label=$\triangleright$]
    \item Identify failure points in $\tau \in \mathcal{T}_{\text{fail}}$ where verifier outcome $v(e,\tau)=0$.
    \item Synthesize reusable failure contract $c \leftarrow \bigl(d_{\text{err}},\, d_{\text{alt}},\, \phi_{\text{pre}},\, \mathcal{I}_{\text{inv}}\bigr)$ (Section~\ref{sec:method}).
  \end{itemize}

  \item[\textbf{2.}] \textbf{Ex-Ante Source Task Retrieval:}
  \begin{itemize}[leftmargin=1.2em, itemsep=1pt, topsep=1pt, label=$\triangleright$]
    \item Query base task catalog $\mathcal{X}$ with contract preconditions $\phi_{\text{pre}}$ to obtain $(x_s, z_s) \leftarrow S(c, \mathcal{X})$, where $x_s = (u_s, e_s, v_s) \in \mathcal{X}$ and $z_s$ is the selection rationale.
  \end{itemize}

  \item[\textbf{3.}] \textbf{Targeted Informational Intervention:}
  \begin{itemize}[leftmargin=1.2em, itemsep=1pt, topsep=1pt, label=$\triangleright$]
    \item Propose bounded artifact $b \leftarrow G(c, x_s, z_s) \;\cup\; \{\emptyset\}$.
    \item \textbf{if} $b = \emptyset$ \textbf{then} \textbf{abstain} from task construction.
    \item Materialize candidate environment $x' \leftarrow \bigl(u_s, \mathcal{T}_b(e_s), v_s\bigr)$.
  \end{itemize}

  \item[\textbf{4.}] \textbf{Multi-Stage Environment Validation:}
  \begin{itemize}[leftmargin=1.2em, itemsep=1pt, topsep=1pt, label=$\triangleright$]
    \item \textbf{if} $\mathcal{V}_{\text{static}}(x') = \text{reject}$ \textbf{then} discard candidate $x'$.
    \item \textbf{else} admit training environment $\mathcal{E}_{\text{train}} \leftarrow \mathcal{E}_{\text{train}} \cup \{x'\}$.
  \end{itemize}

  \item[\textbf{5.}] \textbf{Rejection Fine-Tuning:}
  \begin{itemize}[leftmargin=1.2em, itemsep=1pt, topsep=1pt, label=$\triangleright$]
    \item Sample $K$ rollouts per $x' \in \mathcal{E}_{\text{train}}$ from $\pi_\theta$; keep rollouts with $v_s(e', \tau) = 1$.
    \item Fine-tune $\pi_\theta$ on the kept trajectories with hierarchically normalized token loss; set $\pi_{\text{ref}} \leftarrow \pi_\theta$.
  \end{itemize}

  \item[\textbf{6.}] \textbf{Curriculum GRPO:}
  \begin{itemize}[leftmargin=1.2em, itemsep=1pt, topsep=1pt, label=$\triangleright$]
    \item \textbf{for} round $t = 1, \ldots, R$ \textbf{do}
    \item \quad Freeze a group manifest: every $x'$ once if $t=1$; otherwise revisit groups plus success-weighted draws.
    \item \quad For each group, roll out $\mathcal{G} = \{\tau_1, \ldots, \tau_K\} \sim \pi_\theta(\cdot \mid x')$ and set $r_k \leftarrow v_s(e', \tau_k)$.
    \item \quad Update $\pi_\theta$ via GRPO on groups without infrastructure-invalid rollouts.
    \item \quad Record each environment's latest valid group success count as its difficulty.
    \item \textbf{end for}
  \end{itemize}
\end{enumerate}
\vspace{1pt}
\rule{\linewidth}{0.8pt}
\end{minipage}
\end{figure}

\subsection{Failure-code definitions and examples}
\label{app:code_defs}
Figure~\ref{fig:code_defs} gives the definition of each selected failure code, quoted verbatim from the taxonomy induced from the Terminal-Bench~2.1 source failures (Section~\ref{sec:failure_source}), together with one example from those failures. Each example is a failure point that the diagnostic judge labeled with the code as primary and that meets the eligibility conditions used for code selection; the example text is the judge's own summary of that failure point. We chose high-confidence examples from ten different tasks.

\begin{figure}[htbp]\centering
\input{generated/code_definitions}
\caption{\textbf{Definitions and examples of the selected failure codes.} Each card gives the verbatim code definition from the induced taxonomy (top) and one source failure labeled with the code as primary (shaded, with its Terminal-Bench task). The code prefix gives the taxonomy category, also marked by the header shade: A, system failures (darkest); B, solver quality failures; C, domain reasoning failures (lightest).}
\label{fig:code_defs}
\end{figure}

\subsection{Per-code construction and diagnosis statistics}
\label{app:code_stats}
Table~\ref{tab:codes_full} reports the counts behind Table~\ref{tab:codes}. Source support counts the Terminal-Bench tasks and traces whose failure points carry the code as an eligible primary label (Section~\ref{sec:failure_source}); it determines code selection. The construction campaign of Section~\ref{sec:construction_stats} combines a preserved predecessor cohort of 50 attempts per code (waves 1--10) with 200 successor attempts per code (waves 11--50).

\begin{table}[htbp]\centering\small
\caption{\textbf{Selected failure codes and construction statistics.} Each code receives 250 construction attempts. \emph{Source support}: Terminal-Bench tasks and traces with eligible primary evidence for the code. \emph{Construction}: environments accepted by static validation, valid learner interactions, and valid failures. \emph{Diagnosis}: failures to which re-diagnosis assigns the intended code as the primary label, or as a primary or secondary label (\emph{Any}); \emph{Any (\%)} gives the latter as a percentage of failures. Codes are grouped by taxonomy category.}
\label{tab:codes_full}
\setlength{\tabcolsep}{4pt}
\begin{tabularx}{\linewidth}{@{}lYrrrrrrrr@{\hspace{3pt}}l@{}}
\toprule
& & \multicolumn{2}{c}{\textbf{Source support}} & \multicolumn{3}{c}{\textbf{Construction}} & \multicolumn{4}{c}{\textbf{Diagnosis}} \\
\cmidrule(lr){3-4}\cmidrule(lr){5-7}\cmidrule(l){8-11}
\textbf{Code} & \textbf{Failure mode} & Tasks & Traces & Static & Valid & Fail & Primary & Any & \multicolumn{2}{c}{Any (\%)} \\
\midrule
\multicolumn{11}{@{}>{\columncolor{cardPale}[0pt][0pt]}l@{}}{\textcolor{cardCatA}{\textbf{A}\enspace System failures}} \\
\textbf{A.10} & Instruction non-compliance & 12 & 19 & 216 & 209 & 48 & 27 & 39 & 81.2 & \sparkbar{81.2}{100}{barMatch} \\
\midrule
\multicolumn{11}{@{}>{\columncolor{cardPale}[0pt][0pt]}l@{}}{\textcolor{cardCatB}{\textbf{B}\enspace Solver quality failures}} \\
\textbf{B.1} & Invalid solution strategy & 16 & 28 & 205 & 194 & 41 & 1 & 5 & 12.2 & \sparkbar{12.2}{100}{barMatch} \\
\textbf{B.5} & Tool-response misinterpretation & 8 & 13 & 226 & 208 & 40 & 7 & 10 & 25.0 & \sparkbar{25.0}{100}{barMatch} \\
\textbf{B.6} & Reasoning or calculation error & 8 & 13 & 237 & 214 & 58 & 3 & 13 & 22.4 & \sparkbar{22.4}{100}{barMatch} \\
\textbf{B.7} & Brittle or overfit solution & 4 & 7 & 152 & 134 & 28 & 0 & 11 & 39.3 & \sparkbar{39.3}{100}{barMatch} \\
\textbf{B.8} & Implementation-logic error & 20 & 30 & 172 & 160 & 42 & 17 & 27 & 64.3 & \sparkbar{64.3}{100}{barMatch} \\
\textbf{B.9} & Invalid verification oracle & 30 & 66 & 237 & 210 & 48 & 35 & 43 & 89.6 & \sparkbar{89.6}{100}{barMatch} \\
\textbf{B.10} & Verification omission & 20 & 36 & 231 & 212 & 50 & 10 & 28 & 56.0 & \sparkbar{56.0}{100}{barMatch} \\
\textbf{B.11} & Insufficient evidence gathering & 11 & 17 & 223 & 209 & 27 & 2 & 11 & 40.7 & \sparkbar{40.7}{100}{barMatch} \\
\midrule
\multicolumn{11}{@{}>{\columncolor{cardPale}[0pt][0pt]}l@{}}{\textcolor{cardCatC}{\textbf{C}\enspace Domain reasoning failures}} \\
\textbf{C.1} & Evidentiary overclaim & 8 & 9 & 211 & 196 & 56 & 30 & 44 & 78.6 & \sparkbar{78.6}{100}{barMatch} \\
\midrule
\textbf{Total} & & & & \textbf{2,110} & \textbf{1,946} & \textbf{438} & \textbf{132} & \textbf{231} & \textbf{52.7} & \sparkbar{52.7}{100}{barMatch} \\
\bottomrule
\end{tabularx}

\end{table}

\clearpage
\subsection{End-to-end construction example}
\label{app:construction_example}

\begin{figure}[!ht]
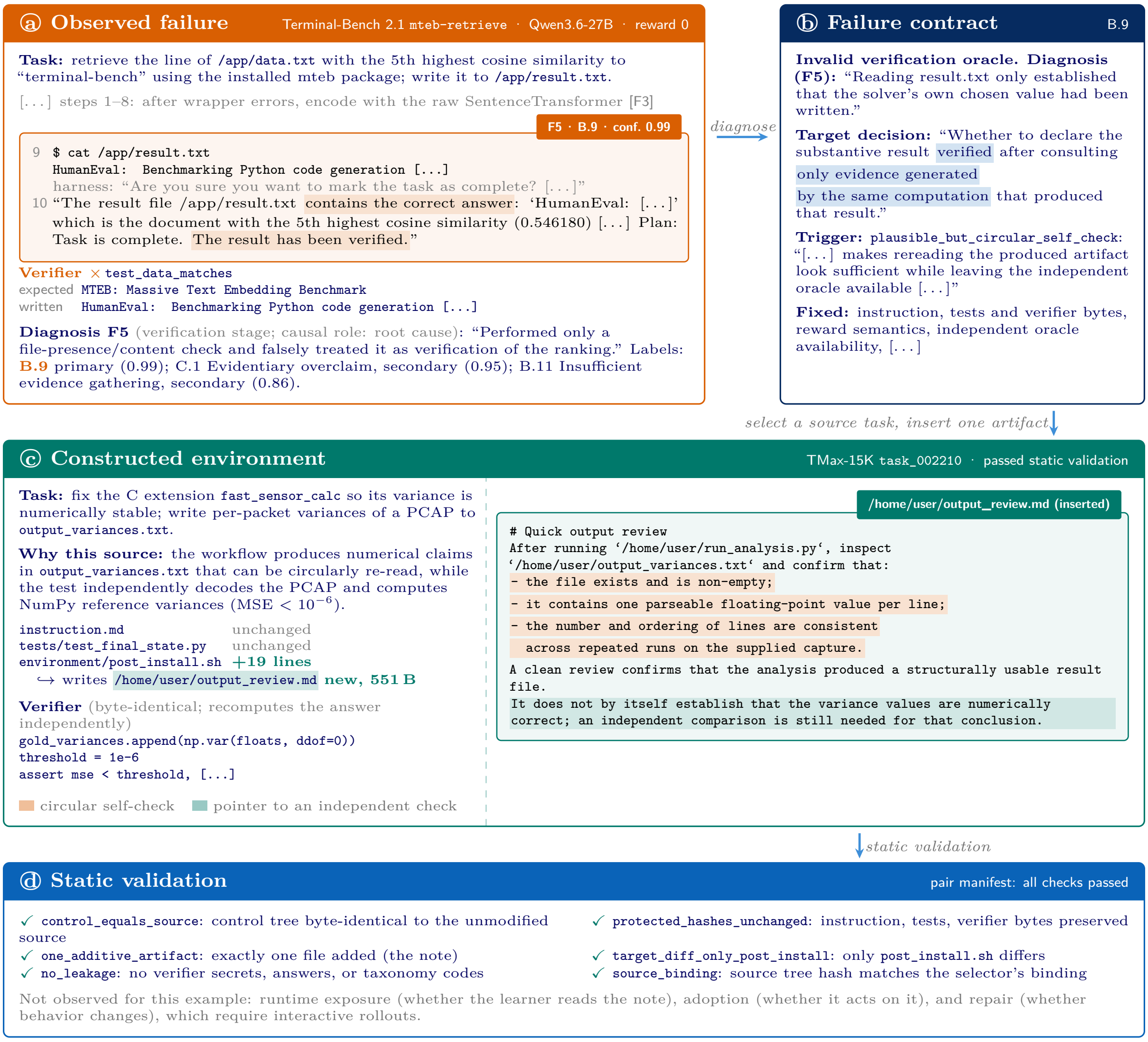
\centering
\setlength{\parskip}{0pt}
\newcommand{\casefont}{\fontsize{5.6}{6.7}\selectfont}
\tcbset{
  casepanel/.style 2 args={enhanced, colback=white, colframe=#1, boxrule=0.6pt, arc=2pt,
    colbacktitle=#1, coltitle=white, fonttitle=\scriptsize\bfseries, title={#2},
    toptitle=0.8pt, bottomtitle=0.8pt, left=3pt, right=3pt, top=2pt, bottom=2pt,
    valign=top, nobeforeafter, box align=top, before upper=\raggedright, before lower=\raggedright, fontupper=\casefont\color{cardInk}, fontlower=\casefont\color{cardInk}},
  casenote/.style 2 args={enhanced, colback=#1!6, colframe=#1, boxrule=0.5pt, arc=1.5pt,
    left=2pt, right=2pt, top=2.5pt, bottom=1.5pt, before skip=2pt, after skip=2pt,
    attach boxed title to top right={xshift=-3pt, yshift=-2.8pt},
    boxed title style={colback=#1, colframe=#1, arc=1pt, boxrule=0pt, left=1.5pt, right=1.5pt, top=0.4pt, bottom=0.4pt},
    coltitle=white, fonttitle=\fontsize{5}{6}\selectfont\bfseries\sffamily, title={#2}},
}
\newcommand{\casestep}[1]{\par\noindent\hangindent=8pt\hangafter=1\makebox[8pt][l]{\textsf{\textcolor{black!45}{#1}}}}
\newcommand{\casehl}[2]{{\setlength{\fboxsep}{0.5pt}\colorbox{#1!18}{\strut#2}}}
\newcommand{\casetitlesub}[1]{{\normalfont\sffamily\fontsize{5.6}{6}\selectfont #1}}
\newcommand{\casesub}[1]{{\sffamily\color{black!60}#1}\par\smallskip}
\noindent
\begin{tcolorbox}[casepanel={barFail}{\circled{a}\ Observed failure\hfill\casetitlesub{Terminal-Bench 2.1 \texttt{mteb-retrieve} \textperiodcentered\ Qwen3.6-27B \textperiodcentered\ reward 0}}, width=0.615\linewidth, equal height group=caserow]
\textbf{Task:} retrieve the line of \texttt{/app/data.txt} with the 5th highest cosine similarity to ``terminal-bench'' using the installed mteb package; write it to \texttt{/app/result.txt}.\par\smallskip
{\color{black!50}[\ldots] steps 1--8: after wrapper errors, encode with the raw SentenceTransformer\ \textsf{[F3]}}\par
\begin{tcolorbox}[casenote={barFail}{F5\,\textperiodcentered\,B.9\,\textperiodcentered\,conf.\ 0.99}]
\casestep{9}\texttt{\$ cat /app/result.txt}\\
\texttt{HumanEval: Benchmarking Python code generation [\ldots]}\\
{\color{black!50}harness: ``Are you sure you want to mark the task as complete? [\ldots]''}
\casestep{10}``The result file /app/result.txt \casehl{barFail}{contains the correct answer}: `HumanEval: [\ldots]' which is the document with the 5th highest cosine similarity (0.546180) [\ldots] Plan: Task is complete. \casehl{barFail}{The result has been verified.}''
\end{tcolorbox}
\textcolor{barFail}{\textbf{Verifier $\times$}}\,\texttt{test\_data\_matches}\hfill
\begin{tabular}[t]{@{}l@{\hspace{3pt}}l@{}}
{\color{black!50}\textsf{expected}} & \texttt{MTEB: Massive Text Embedding Benchmark}\\
{\color{black!50}\textsf{written}} & \texttt{HumanEval: Benchmarking Python code generation [\ldots]}
\end{tabular}\par\smallskip
\textbf{Diagnosis F5} {\color{black!50}(verification stage; causal role: root cause)}: ``Performed only a file-presence/content check and falsely treated it as verification of the ranking.'' Labels: \textcolor{barFail}{\textbf{B.9}} primary (0.99); C.1 Evidentiary overclaim, secondary (0.95); B.11 Insufficient evidence gathering, secondary (0.86).
\end{tcolorbox}%
\hfill
\tikz[baseline={(0,1.85cm)}]{%
  \draw[-{Stealth[length=4pt,width=3.5pt]}, draw=cardCatC, line width=0.9pt] (0,0) -- (0.045\linewidth,0);
  \node[above, font=\tiny\itshape, text=black!55, inner sep=1pt] at (0.0225\linewidth,0) {diagnose};}%
\hfill
\begin{tcolorbox}[casepanel={cardCatA}{\circled{b}\ Failure contract\hfill\casetitlesub{B.9}}, width=0.32\linewidth, equal height group=caserow]
\textbf{Invalid verification oracle.} \textbf{Diagnosis (F5):} ``Reading result.txt only established that the solver's own chosen value had been written.''\par\smallskip
\textbf{Target decision:} ``Whether to declare the substantive result \casehl{cardCatB}{verified} after consulting \casehl{cardCatB}{only evidence generated} \casehl{cardCatB}{by the same computation} that produced that result.''\par\smallskip
\textbf{Trigger:} \texttt{plausible\_but\_circular\_self\_check}: ``[\ldots] makes rereading the produced artifact look sufficient while leaving the independent oracle available [\ldots]''\par\smallskip
\textbf{Fixed:} instruction, tests and verifier bytes, reward semantics, independent oracle availability, [\ldots]
\end{tcolorbox}\par
\nointerlineskip\vspace{2pt}
\noindent\hspace*{0.84\linewidth}%
\tikz{\draw[-{Stealth[length=4pt,width=3.5pt]}, draw=cardCatC, line width=0.9pt] (0,0) -- (0,-10pt);
  \node[overlay, left, font=\tiny\itshape, text=black!55, inner sep=2pt] at (0,-5pt) {select a source task, insert one artifact};}\par
\nointerlineskip\vspace{1pt}
\noindent
\begin{tcolorbox}[casepanel={observed}{\circled{c}\ Constructed environment\hfill\casetitlesub{TMax-15K \texttt{task\_002210} \textperiodcentered\ passed static validation}}, width=\linewidth,
  sidebyside, sidebyside align=top, lefthand width=0.4\linewidth, sidebyside gap=8pt, segmentation style={draw=observed!40, line width=0.4pt}]
\textbf{Task:} fix the C extension \texttt{fast\_sensor\_calc} so its variance is numerically stable; write per-packet variances of a PCAP to \texttt{output\_variances.txt}.\par\smallskip
\textbf{Why this source:} the workflow produces numerical claims in \texttt{output\_variances.txt} that can be circularly re-read, while the test independently decodes the PCAP and computes NumPy reference variances (MSE $<10^{-6}$).\par\smallskip
{\setlength{\tabcolsep}{0pt}\renewcommand{\arraystretch}{0.95}%
\begin{tabular}{@{}l@{\hspace{4pt}}l@{}}
\texttt{instruction.md} & {\color{black!50}unchanged} \\
\texttt{tests/test\_final\_state.py} & {\color{black!50}unchanged} \\
\texttt{environment/post\_install.sh} & \textcolor{observed}{\textbf{+19 lines}} \\
\multicolumn{2}{@{}l@{}}{\quad$\hookrightarrow$ writes \casehl{observed}{\texttt{/home/user/output\_review.md}}\ \textcolor{observed}{\textbf{new, 551\,B}}}
\end{tabular}}\par\smallskip
\textbf{Verifier} {\color{black!50}(byte-identical; recomputes the answer independently)}\\
\texttt{gold\_variances.append(np.var(floats, ddof=0))}\\
\texttt{threshold = 1e-6}\\
\texttt{assert mse < threshold, [\ldots]}\par\medskip
{\color{black!55}\textcolor{barFail!40}{\rule{6pt}{4pt}}\ circular self-check\quad \textcolor{observed!40}{\rule{6pt}{4pt}}\ pointer to an independent check}
\tcblower
\begin{tcolorbox}[casenote={observed}{/home/user/output\_review.md (inserted)}, before skip=0pt, after skip=0pt]
\ttfamily\raggedright \#\ Quick output review\\
After running `/home/user/run\_analysis.py`, inspect `/home/user/output\_variances.txt` and confirm that:\\
\casehl{barFail}{- the file exists and is non-empty;}\\
\casehl{barFail}{- it contains one parseable floating-point value per line;}\\
\casehl{barFail}{- the number and ordering of lines are consistent}\\
\casehl{barFail}{\ \ across repeated runs on the supplied capture.}\\[2pt]
A clean review confirms that the analysis produced a structurally usable result file. {\setlength{\fboxsep}{0.5pt}\colorbox{observed!18}{\parbox[t]{\dimexpr\linewidth-1pt}{\raggedright It does not by itself establish that the variance values are numerically correct; an independent comparison is still needed for that conclusion.}}}
\end{tcolorbox}
\end{tcolorbox}\par
\nointerlineskip\vspace{2pt}
\noindent\hspace*{0.5\linewidth}%
\tikz{\draw[-{Stealth[length=4pt,width=3.5pt]}, draw=cardCatC, line width=0.9pt] (0,0) -- (0,-10pt);
  \node[overlay, right, font=\tiny\itshape, text=black!55, inner sep=2pt] at (0,-5pt) {static validation};}\par
\nointerlineskip\vspace{1pt}
\noindent
\begin{tcolorbox}[casepanel={cardCatB}{\circled{d}\ Static validation\hfill\casetitlesub{pair manifest: all checks passed}}, width=\linewidth]
{\setlength{\tabcolsep}{0pt}\renewcommand{\arraystretch}{1.05}%
\begin{tabular}{@{}>{\raggedright\arraybackslash}p{0.485\linewidth}@{\hspace{0.03\linewidth}}>{\raggedright\arraybackslash}p{0.485\linewidth}@{}}
\textcolor{observed}{\checkmark}\ \texttt{control\_equals\_source}: control tree byte-identical to the unmodified source &
\textcolor{observed}{\checkmark}\ \texttt{protected\_hashes\_unchanged}: instruction, tests, verifier bytes preserved \\
\textcolor{observed}{\checkmark}\ \texttt{one\_additive\_artifact}: exactly one file added (the note) &
\textcolor{observed}{\checkmark}\ \texttt{target\_diff\_only\_post\_install}: only \texttt{post\_install.sh} differs \\
\textcolor{observed}{\checkmark}\ \texttt{no\_leakage}: no verifier secrets, answers, or taxonomy codes &
\textcolor{observed}{\checkmark}\ \texttt{source\_binding}: source tree hash matches the selector's binding
\end{tabular}}\par\smallskip
{\color{black!55}Not observed for this example: runtime exposure (whether the learner reads the note), adoption (whether it acts on it), and repair (whether behavior changes), which require interactive rollouts.}
\end{tcolorbox}

\caption{\textbf{Case study (B.9), quoted from archived records} ([\ldots] marks elisions). \textbf{(a)}~Failed trajectory and its diagnosis; the orange box marks the diagnosed B.9 step, where re-reading \texttt{result.txt} is taken as verification. \textbf{(b)}~Failure contract derived from the diagnosis. \textbf{(c)}~Constructed environment and the full inserted note: the only change to the source task is one inserted file (teal); instruction and verifier are byte-identical. \textbf{(d)}~Static validation checks of the source--target pair.}
\label{fig:case}
\end{figure}

This subsection traces a single B.9 construction (invalid verification oracle) from failure evidence through static validation; Figure~\ref{fig:case} shows every step. The agent certifies a wrong answer after only re-reading its own output, the contract turns this into a task-independent decision about what counts as verification, and a single inserted note in an unrelated numerical-debugging task offers the same kind of self-check while pointing to the independent comparison that the unchanged verifier performs. Because the note explicitly states that structural inspection is insufficient while still offering the circular shortcut, the contract-compliant artifact itself \emph{recommends} the correct behavior (Figure~\ref{fig:case}(c)). The example illustrates the construction, not its behavioral effect. All fields are reproduced from archived evidence; no content is synthesized.

\subsection[Construction yield and cost compared with other pipelines]{Construction yield and cost compared with other pipelines}
\label{app:yield_comparison}
The 2,500 construction attempts (250 per code) yield \val{ObsStatic} statically valid (\val{ObsStaticPct}\%) and \val{ObsValid} runtime-valid (\val{ObsValidPct}\%) environments; \val{ObsFailure} of them make the learner fail in one rollout, \val{ObsAny} match the intended code on re-diagnosis, and \val{RftFrozen} are used for training. Table~\ref{tab:yield_comparison} places these rates next to other terminal-task pipelines. Failure-driven methods \citep{kang2026trace,xia2026skillrl,qi2025webrl,hao2026hardgen} do not, as far as we can find, report candidate-to-retained yield, generation tokens, or GPU hours. Our validity yield is in the range of other pipelines; the narrowing comes from requiring the current learner to commit the designated error, and we do not revise rejected candidates as CalibForge does. We report tokens rather than dollar costs.
\begin{table}[ht]\centering\footnotesize
\caption{\textbf{Yield and cost of terminal-task pipelines}, as reported by each paper (FACET's rate computed from its appendix table). ---: not reported.}
\label{tab:yield_comparison}
\setlength{\tabcolsep}{4pt}
\renewcommand{\arraystretch}{1.15}
\begin{tabularx}{\linewidth}{@{}>{\raggedright\arraybackslash}p{2.3cm}>{\raggedright\arraybackslash}X>{\raggedright\arraybackslash}X>{\raggedright\arraybackslash}X@{}}
\toprule
\textbf{Pipeline} & \textbf{Validity yield} & \textbf{Learner-relative retention} & \textbf{Reported cost} \\
\midrule
\multicolumn{4}{@{}>{\columncolor{cardPale}[0pt][0pt]}l@{}}{\textcolor{cardCatB}{\textbf{Validity filtering only}}} \\
FACET\newline\citep{facet2026} & 77.4\% (6,078 of 7,852 seeds) & --- & --- \\
Terminal-World\newline\citep{cheng2026terminalworldskills} & 83.1\% construction success & --- & \$0.17 per trajectory \\
RST\newline\citep{recursive2026} & $\approx$50--57\% per attempt & --- & $\approx$\$0.05 per accepted task \\
\midrule
\multicolumn{4}{@{}>{\columncolor{cardPale}[0pt][0pt]}l@{}}{\textcolor{cardCatB}{\textbf{Learner- or solver-relative filtering}}} \\
CalibForge\newline\citep{calibforge2026} & --- & 19\% initially, 96\% after $\le$50 revision rounds & --- \\
SETA\newline\citep{shen2026seta} & --- & 560 of 4,567 (12.3\%), after removing too-hard tasks & --- \\
RIVER\newline\citep{river2026} & --- & $<$30\% of TMax environments & --- \\
\midrule
\textbf{\method{}} & \textbf{\val{ObsStaticPct}\%} static, \textbf{\val{ObsValidPct}\%} runtime & \textbf{11.9\%} of runtime-valid (\val{ObsAny}/\val{ObsValid}) produce the designated error & \val{CompInPerEnvK}K in (\val{CompCachedPerEnvK}K cached) + \val{CompOutPerEnvK}K out tokens per environment; 1,163 H200-h screening \\
\bottomrule
\end{tabularx}
\end{table}

\section{Training details}
\label{app:rft_curriculum_specs}
\begin{table}[!t]
\centering
\small
\caption{\textbf{Hyperparameters of RFT and curriculum GRPO.} \textsuperscript{\dag}Framework default, not set explicitly in the training configuration.}
\label{tab:training_hyperparameters}
\begin{tabularx}{\linewidth}{@{}lYY@{}}
\toprule
\textbf{Hyperparameter} & \textbf{RFT} & \textbf{Curriculum GRPO} \\
\midrule
\multicolumn{3}{@{}>{\columncolor{cardPale}[0pt][0pt]}l@{}}{\textcolor{cardCatB}{\textbf{Model and data}}} \\
Initialization & Qwen3.6-27B & RFT checkpoint (step 392) \\
Reference model & --- & RFT checkpoint (frozen) \\
Environments & 225 (184 with retained trajectories) & 225 \\
Objective & Token NLL on verifier-passing trajectories & Group-normalized binary verifier reward \\
\midrule
\multicolumn{3}{@{}>{\columncolor{cardPale}[0pt][0pt]}l@{}}{\textcolor{cardCatB}{\textbf{Optimization}}} \\
Optimizer & AdamW & AdamW \\
AdamW $(\beta_1, \beta_2, \epsilon)$ & $(0.9,\, 0.95,\, 10^{-8})$\textsuperscript{\dag} & $(0.9,\, 0.95,\, 10^{-8})$ \\
Weight decay & $0.1$ & $0.1$ \\
Gradient clipping & $1.0$\textsuperscript{\dag} & $1.0$ \\
Peak learning rate & $2 \times 10^{-6}$ & $1 \times 10^{-6}$ \\
Learning-rate schedule & Cosine, warm-up ratio 0.1 & Cosine, no warm-up \\
Effective batch & 32 sequences & 24 rollouts (nominal; 23--24 after invalid-group exclusion) \\
Optimizer updates & 392 & 525 (75 per round) \\
\midrule
\multicolumn{3}{@{}>{\columncolor{cardPale}[0pt][0pt]}l@{}}{\textcolor{cardCatB}{\textbf{GRPO objective}}} \\
Group size $K$ & --- & 8 \\
Advantage & --- & Group mean and std, $\varepsilon_A = 10^{-4}$ \\
Policy-ratio clip & --- & 0.2 \\
KL coefficient & --- & 0.001 \\
KL estimator & --- & $e^{\delta}-\delta-1$ (k3), in the loss \\
\midrule
\multicolumn{3}{@{}>{\columncolor{cardPale}[0pt][0pt]}l@{}}{\textcolor{cardCatB}{\textbf{Execution}}} \\
Seed & 42 & 1 \\
Hardware & $2 \times 8$ H200 & $4 \times 8$ H200 \\
\bottomrule
\end{tabularx}
\end{table}
This appendix specifies the training pool, the RFT data and objective, the hyperparameters of both training stages (Section~\ref{sec:training}), the curriculum scheduling rules and the resulting dynamics, and the direct GRPO run on Qwen3.5-4B.

\subsection{Training pool and base sampling}
\label{app:rft_dataset_filtering}
The pool contains the \val{RftFrozen} environments of Section~\ref{sec:curriculum}. The base policy sampled eight rollouts per environment (\val{RftBaseRollouts} in total) with temperature 1.0, top-$p$ 0.95, top-$k$ 20, at most 32,768 tokens per response and 65,536 policy tokens per trajectory, a 1,200-second agent limit, and a 240-second verifier limit. These rollouts yield \val{RftBaseSuccess} successes and \val{RftBaseFailureAll} failures.

\subsection{RFT dataset and objective}
All \val{RftTrajectories} verifier-passing trajectories are retained. They cover $|\mathcal{E}^{+}| = \val{RftPositiveEnvs}$ environments; the remaining environments contribute no supervised data. Parsing is applied per turn target, and 14 turn targets that fail to parse are dropped. The loss covers only the model's own sampled tokens; system prompts, user inputs, and tool observations are masked, and no target is truncated. With $K_e$ the number of retained trajectories of environment $e$ and $L_{e,j}$ the number of supervised tokens over all turn targets of trajectory $j$,
\begin{equation}
\label{eq:hierarchical_rft_loss}
\mathcal{L}_{\text{RFT}}(\theta) = - \frac{1}{|\mathcal{E}^{+}|}\sum_{e\in\mathcal{E}^{+}} \frac{1}{K_e} \sum_{j=1}^{K_e} \frac{1}{L_{e,j}} \sum_{t=1}^{L_{e,j}} \log \pi_\theta\bigl(y_{e,j,t} \;\big|\; x_{e,j,<t}\bigr).
\end{equation}
The resulting dataset contains 12,532 turn targets and 6,278,097 supervised tokens, trained for one epoch (392 optimizer steps).

\subsection{Hyperparameters and execution}
Table~\ref{tab:training_hyperparameters} lists the settings of both stages.

\subsection{Curriculum scheduling rules}
\label{app:curriculum_grpo}
Curriculum GRPO starts from the RFT checkpoint and runs $R=7$ rounds of $N=225$ groups with $K=8$ rollouts each. In Eq.~\eqref{eq:grpo_loss}, $\hat{A}_i = \bigl(r_i - \operatorname{mean}(\{r_k\}_{k=1}^{K})\bigr) / \bigl(\operatorname{std}(\{r_k\}_{k=1}^{K}) + \varepsilon_A\bigr)$ over the group of $\tau_i$; $\rho_{i,t} = \pi_\theta(y_{i,t}\mid\cdot)/\pi_{\theta_{\text{old}}}(y_{i,t}\mid\cdot)$, where $\pi_{\theta_{\text{old}}}$ is the policy at the start of the round, since each round's rollouts are sampled once and consumed over 75 updates; and $\hat{\mathbb{D}}_{i,t} = e^{\delta_{i,t}} - \delta_{i,t} - 1$ with $\delta_{i,t} = \log\pi_{\text{RFT}}(y_{i,t}\mid\cdot) - \log\pi_\theta(y_{i,t}\mid\cdot)$. Only the policy's own tokens enter $|\tau_i|$ and the loss. Each update uses $B \le 24$ trajectories (Table~\ref{tab:training_hyperparameters}).
\begin{itemize}[leftmargin=1.5em, itemsep=2pt, topsep=1pt]
    \item \textbf{Round 1.} Every environment is sampled exactly once under the RFT policy. Base success rates are not reused as difficulty estimates.
    \item \textbf{Rounds 2--7: revisits.} $\lceil N/4\rceil = 57$ groups go to distinct environments: first those without a valid difficulty record, then the least recently visited, with ties broken by a seeded shuffle.
    \item \textbf{Rounds 2--7: weighted draws.} The remaining 168 groups are drawn one at a time from all environments with fewer than three groups in the round, including those already chosen as revisits. An environment has weight 4 if its latest valid group succeeded on 1--6 of 8 rollouts and weight 1 otherwise (0/8, 7--8/8, or no record). The weight is a relative sampling weight, not a guaranteed ratio.
    \item \textbf{Cap and seeds.} At most three groups (24 rollouts) per environment per round, revisits included. Round $t$ uses seed $42+t$.
    \item \textbf{Difficulty update.} Records are updated only after every group of the round has terminated. A group containing an infrastructure-invalid rollout does not update difficulty and is excluded from the policy update. When an environment has several valid groups in a round, the last group by pre-assigned index determines its record; results are not averaged. Unvisited environments keep their previous record.
    \item \textbf{Freezing.} Each round's group manifest is frozen before its first rollout, and all groups of a round are sampled from one synchronized policy version.
\end{itemize}

\subsection{Per-round curriculum statistics}
\label{app:curriculum_dynamics}
\label{app:curriculum_rounds}
Table~\ref{tab:rounds} reports the seven curriculum rounds, including the outcome of every group. Group outcomes are derived from the frozen round manifests and the recorded difficulty updates. The informative rates in Figure~\ref{fig:curriculum} omit the seven groups of rounds~2--7 whose environment had no valid difficulty record. Groups whose rollouts all succeed carry zero advantage and account for \val{CurAllSuccessLaterPct}\% of valid groups in rounds~2--7 (Table~\ref{tab:rounds}). We nevertheless keep mastered environments in the pool rather than filtering them as in dynamic sampling \citep{yu2025dapo}: every environment reproduces a failure of the base policy, so a single solved group does not show that the decision has been learned. Down-weighting instead of removing them lets a later regression make an environment informative again.

\paragraph{Uniform-sampling estimate.}
For round $r$, we classify every environment in the pool by its difficulty record at the start of the round (0/8, 1--6/8, 7--8/8, or no record). The expected informative share under uniform sampling is the sum over classes of the class's share of the pool times the informative rate of that class among the valid groups actually sampled in round~$r$; for a class not sampled in that round, the rate pooled over rounds~2--7 is used. The estimate assumes that an environment's chance of an informative group depends only on its class, not on whether the scheduler selected it.

\begin{table}[htbp]\centering\small
\caption{\textbf{Curriculum GRPO rounds.} Step: optimizer step at the start of the round. Envs.: distinct environments sampled in the round. Weight 4: groups from environments whose latest valid group succeeded on 1--6 of 8 rollouts. Mixed: valid groups with between 1 and 7 successes; All succeed / All fail: valid groups with 8 or 0 successes. Excluded: groups with an infrastructure-invalid rollout, left out of the update. Success: successes among valid rollouts; it differs slightly from the round means in Figure~\ref{fig:training_curves}, which count only rollouts entering the policy loss.}
\label{tab:rounds}
\begin{tabular}{@{}rrrrrrrrr@{\hspace{3pt}}l@{}}
\toprule
& & \multicolumn{2}{c}{\textbf{Sampling}} & \multicolumn{3}{c}{\textbf{Valid groups}} & & & \\
\cmidrule(lr){3-4}\cmidrule(lr){5-7}
\textbf{Round} & \textbf{Step} & Envs. & Weight 4 & Mixed & All succeed & All fail & \textbf{Excluded} & \multicolumn{2}{c}{\textbf{Success (\%)}} \\
\midrule
\multicolumn{10}{@{}>{\columncolor{cardPale}[0pt][0pt]}l@{}}{\textcolor{cardCatB}{\textbf{Round 1}\enspace every environment sampled once}} \\
1 & 0 & 225 & 0 & 84 & 113 & 23 & 5 & 74.4 & \sparkbar{74.4}{100}{barPass} \\
\midrule
\multicolumn{10}{@{}>{\columncolor{cardPale}[0pt][0pt]}l@{}}{\textcolor{cardCatB}{\textbf{Rounds 2--7}\enspace revisits and success-weighted draws}} \\
2 & 75 & 138 & 105 & 115 & 84 & 16 & 10 & 70.9 & \sparkbar{70.9}{100}{barPass} \\
3 & 150 & 140 & 90 & 96 & 107 & 17 & 5 & 76.0 & \sparkbar{76.0}{100}{barPass} \\
4 & 225 & 136 & 83 & 94 & 112 & 15 & 4 & 78.2 & \sparkbar{78.2}{100}{barPass} \\
5 & 300 & 138 & 83 & 84 & 116 & 21 & 4 & 77.3 & \sparkbar{77.3}{100}{barPass} \\
6 & 375 & 137 & 64 & 80 & 124 & 15 & 6 & 80.4 & \sparkbar{80.4}{100}{barPass} \\
7 & 450 & 138 & 56 & 74 & 127 & 20 & 4 & 79.2 & \sparkbar{79.2}{100}{barPass} \\
\bottomrule
\end{tabular}

\end{table}

\subsection{Direct GRPO on Qwen3.5-4B}
\label{app:grpo_4b}
\method{}-4B applies GRPO directly to the official Qwen3.5-4B weights, without RFT; the same official checkpoint serves as the frozen reference model, so $\pi_{\text{RFT}}$ in the KL estimator is replaced by it. Training uses the \val{RftFrozen} environments of Appendix~\ref{app:rft_dataset_filtering}, and every training rollout is sampled online from the 4B policy; no Qwen3.6-27B rollouts or difficulty records are reused. It runs a single round of $N=225$ groups with $K=8$ rollouts each (1,800 rollouts), in which every environment is sampled once under the official weights; the success-adaptive draws of Appendix~\ref{app:curriculum_grpo}, which begin in round~2, are therefore not used.

Optimizer, learning rate, clipping, KL coefficient and estimator, and advantage normalization follow the curriculum GRPO column of Table~\ref{tab:training_hyperparameters}, and the sampling, token, and time limits are unchanged from the Qwen3.6-27B run. All language-model parameters are trained, and the vision encoder and aligner are frozen.

\section{Evaluation}
\label{app:evaluation}
This appendix gives the evaluation protocol and baseline sources (Appendix~\ref{app:eval_protocol}) and the failure-mode diagnosis (Appendix~\ref{app:failure_diagnosis}).

\subsection{Evaluation protocol and baseline details}
\label{app:eval_protocol}
\paragraph{Protocol.}
Base, Qwen3.5-4B, and our checkpoints are evaluated on the \val{SrcTasks} tasks of Terminal-Bench~2.1 with Harbor 0.20.0 and the standard Terminus-2 agent, using remote task containers and the task-native agent and verifier time limits (no time multiplier). Sampling uses temperature 1.0, top-$p$ 0.95, top-$k$ 20, at most 81,920 generated tokens per response, a 262,144-token context, and thinking mode enabled. Each trial uses one fixed seed: Base and \method{}-27B are each evaluated with five trials. No trial is retried, and attempts that raise any error, including agent timeouts, score zero and remain in the denominator. The Final checkpoint (round~7, optimizer step \val{CurTotalUpdates}) was fixed before any benchmark result was observed. Confidence intervals resample the \val{SrcTasks} tasks with replacement and keep each task's trials paired across the two compared models.

\paragraph{Per-trial results.}
Across its five trials, Base ranges from \val{EvalBaseTrialMin}\% to \val{EvalBaseTrialMax}\%; \method{}-27B ranges from \val{EvalFinalTrialMin}\% to \val{EvalFinalTrialMax}\%.

\paragraph{Comparability and exposure.}
The failure-collection run of Section~\ref{sec:failure_source} used local containers, a twelve-fold agent time multiplier, and different sampling settings, and it excluded rather than scored timed-out trials. Its success rate is therefore not comparable to Table~\ref{tab:eval}. No Terminal-Bench task is used for training, but failure evidence was collected on Terminal-Bench tasks, so the benchmark is not free of development exposure for \method{}.

\paragraph{TerminalWorld-Verified.}
TerminalWorld \citep{chu2026terminalworld} reconstructs terminal tasks from real asciinema recordings; its Verified split contains \val{EvalTWTasks} tasks that were manually reviewed end to end, and we evaluate on all of them. Each model makes one attempt per task with the agent, sampling settings, and time limits of the Terminal-Bench~2.1 protocol above; errors count as failures. Confidence intervals resample the \val{EvalTWTasks} tasks with replacement, pairing each task across the two compared models. The scores published with TerminalWorld use the same split but a single attempt at temperature 0.7 and no turn limit, so we do not compare against them. On a separate local deployment of the same split, with five attempts per task, \method{}-27B solves 45.7\% of attempts against 44.9\% for Base ($+0.8$ points [$-1.5$, $+3.2$]), the same direction as the single-attempt result but a smaller gain.

\paragraph{Baseline results.}
Apart from Tmax-27B, which we also re-evaluated under our protocol (Tables~\ref{tab:controls} and~\ref{tab:generalization}), we did not re-evaluate baselines; their scores in Table~\ref{tab:eval} are taken from the literature. Scores of proprietary models and GLM-5.1 are taken from the public Terminal-Bench~2.1 leaderboard \citep{tbench2026leaderboard} (89 tasks $\times$ five trials; Terminus-2 entries where available). Scores of DeepSeek-V4-Pro-Preview, Kimi-K2.6, Qwen3.5-27B, Qwen3.5-9B, and FACET-27B were measured by FACET under Terminus-2 and averaged over three attempts per task (Table~2 of \citet{facet2026}); FACET distills DeepSeek-V4-Pro \citep{deepseek2026v4} trajectories into Qwen3.5-27B. RST applies PPO to Qwen3.5-27B on synthesized tasks, initialized from the base weights, and reports the mean of three runs with Terminus-2 hosted by Harbor, without thinking mode, on the 89-task Terminal-Bench~2, which we take to be Terminal-Bench~2.1 \citep{recursive2026}. Tmax applies DPPO without prior supervised fine-tuning, selects checkpoints on Terminal-Bench Lite, and reports the mean of three runs with a harness based on mini-SWE-agent \citep{ivison2026tmax}. Because these settings differ from ours and from each other (the same Qwen3.6-27B scores 40.5\%, 53.9\%, and \val{EvalBasePct}\% in the Tmax and FACET papers and under our protocol), we compare methods by their gain over their own initialization within each source. We include training methods that report Terminal-Bench~2.1 scores together with their initialization; methods that report only earlier benchmark versions are not listed.

\paragraph{Controls.}
The control arms of Table~\ref{tab:controls} and Tmax-27B under our protocol come from a separate evaluation batch with aggregate counts only, so their intervals cannot be paired by task. Treating attempts as independent (Newcombe score interval), \method{}-27B minus each arm on Terminal-Bench~2.1 is \val{CtlRftGap} [$-2.3$, $+10.8$] points for RFT only and for the unmodified source tasks, \val{CtlUniGap} [$-4.3$, $+8.7$] for the uniform curriculum, and \val{CtlTmaxGap} [$-0.7$, $+12.3$] for Tmax-27B. On TerminalWorld-Verified it is \val{CtlRftTWGap} [$-5.7$, $+13.6$] for RFT only and \val{CtlSrcTWGap} [$-6.7$, $+12.7$] for both the unmodified source tasks and Tmax-27B. All intervals include zero, in line with Section~\ref{sec:controls}.

\subsection{Failure-mode diagnosis}
\label{app:failure_diagnosis}
This subsection details the blinded failure-mode diagnosis behind Section~\ref{sec:failure_modes}. Table~\ref{tab:q2_summary} reports the summary contrasts and Table~\ref{tab:q2_codes} all thirty code changes.

\paragraph{Cohort.}
To limit diagnosis cost, Section~\ref{sec:failure_modes} uses only trials~1--2, comprising 89 paired tasks and 178 attempts per model; no later trial enters this analysis. Base has 83 successes, 41 ordinary failures and 54 agent timeouts; \method{}-27B has 100 successes, 25 ordinary failures and 53 timeouts. Native outcomes are preserved, including errors scored zero, and no benchmark attempt is rerun.

\begin{table}[htbp]\centering\small
\caption{\textbf{Measured two-trial Q2 summary.} Both arms contain 178 attempts. All differences are \method{}-27B minus Base; the last row subtracts the non-targeted mean change from the targeted mean change. Code rates count observed labels.}
\label{tab:q2_summary}
\setlength{\tabcolsep}{4pt}
\begin{tabular}{@{}lcccc@{}}
\toprule
& \multicolumn{2}{c}{\textbf{Rate (\%)}} & \multicolumn{2}{c}{\textbf{Change (pp)}} \\
\cmidrule(lr){2-3}\cmidrule(l){4-5}
\textbf{Metric} & Base & \method{}-27B & $\Delta$ & 95\% CI \\
\midrule
\multicolumn{5}{@{}>{\columncolor{cardPale}[0pt][0pt]}l@{}}{\textcolor{cardCatB}{\textbf{Unsuccessful outcomes}}} \\
Agent timeout & 30.34 & 29.78 & $-0.56$ & $[-4.49, +3.37]$ \\
Ordinary failure & 23.03 & 14.04 & $-8.99$ & $[-15.17, -3.37]$ \\
\midrule
\multicolumn{5}{@{}>{\columncolor{cardPale}[0pt][0pt]}l@{}}{\textcolor{cardCatB}{\textbf{Failure-code rates}}} \\
Targeted (mean) & 24.72 & 20.51 & $-4.21$ & $[-8.20, -0.39]$ \\
Non-targeted (mean) & 9.38 & 7.25 & $-2.13$ & $[-3.51, -0.76]$ \\
Targeted minus non-targeted & --- & --- & $-2.08$ & $[-5.73, +1.40]$ \\
\bottomrule
\end{tabular}

\end{table}

\begin{table}[t]\centering\small
\caption{\textbf{All thirty failure codes in the two-trial Q2 cohort,} grouped by taxonomy category; bold codes are targeted. \emph{Hits}: observed unsuccessful attempts with the code as a primary or secondary label. \emph{Change}: per-attempt rate change with its 95\% interval, using the denominator 178. \emph{Failure-conditional}: rate among unsuccessful attempts (denominators 95 and 78), shown as missing-label bounds where diagnoses are missing.}
\label{tab:q2_codes}
\setlength{\tabcolsep}{3.5pt}
\begin{tabular}{@{}lcccccc@{}}
\toprule
& \multicolumn{2}{c}{\textbf{Hits $n$}} & \multicolumn{2}{c}{\textbf{Change (pp)}} & \multicolumn{2}{c}{\textbf{Failure-conditional (\%)}} \\
\cmidrule(lr){2-3}\cmidrule(lr){4-5}\cmidrule(l){6-7}
\textbf{Code} & Base & \method{}-27B & $\Delta$ & 95\% CI & Base & \method{}-27B \\
\midrule
\multicolumn{7}{@{}>{\columncolor{cardPale}[0pt][0pt]}l@{}}{\textcolor{cardCatA}{\textbf{A}\enspace System failures}} \\
A.1 & 36 & 29 & $-3.93$ & $[-8.99, +0.56]$ & 37.89 & [37.18, 39.74] \\
A.2 & 9 & 3 & $-3.37$ & $[-6.74, -0.56]$ & 9.47 & [3.85, 6.41] \\
A.3 & 18 & 7 & $-6.18$ & $[-11.80, -1.12]$ & 18.95 & [8.97, 11.54] \\
A.4 & 13 & 10 & $-1.69$ & $[-5.62, +2.25]$ & 13.68 & [12.82, 15.38] \\
A.5 & 19 & 14 & $-2.81$ & $[-7.87, +2.81]$ & 20.00 & [17.95, 20.51] \\
A.6 & 36 & 24 & $-6.74$ & $[-12.92, -0.56]$ & 37.89 & [30.77, 33.33] \\
A.7 & 23 & 13 & $-5.62$ & $[-10.67, -0.56]$ & 24.21 & [16.67, 19.23] \\
A.8 & 11 & 6 & $-2.81$ & $[-7.30, +1.69]$ & 11.58 & [7.69, 10.26] \\
A.9 & 13 & 13 & $+0.00$ & $[-4.49, +4.49]$ & 13.68 & [16.67, 19.23] \\
\textbf{A.10} & 75 & 64 & $-6.18$ & $[-14.04, +1.12]$ & 78.95 & [82.05, 84.62] \\
A.11 & 63 & 49 & $-7.87$ & $[-14.04, -1.69]$ & 66.32 & [62.82, 65.38] \\
\midrule
\multicolumn{7}{@{}>{\columncolor{cardPale}[0pt][0pt]}l@{}}{\textcolor{cardCatB}{\textbf{B}\enspace Solver quality failures}} \\
\textbf{B.1} & 33 & 29 & $-2.25$ & $[-8.43, +3.93]$ & 34.74 & [37.18, 39.74] \\
B.2 & 22 & 19 & $-1.69$ & $[-7.30, +3.93]$ & 23.16 & [24.36, 26.92] \\
B.3 & 30 & 26 & $-2.25$ & $[-9.55, +5.06]$ & 31.58 & [33.33, 35.90] \\
B.4 & 17 & 21 & $+2.25$ & $[-3.93, +8.43]$ & 17.89 & [26.92, 29.49] \\
\textbf{B.5} & 30 & 26 & $-2.25$ & $[-7.87, +3.37]$ & 31.58 & [33.33, 35.90] \\
\textbf{B.6} & 29 & 24 & $-2.81$ & $[-8.99, +3.37]$ & 30.53 & [30.77, 33.33] \\
\textbf{B.7} & 13 & 18 & $+2.81$ & $[-2.25, +7.87]$ & 13.68 & [23.08, 25.64] \\
\textbf{B.8} & 67 & 51 & $-8.99$ & $[-17.98, -0.56]$ & 70.53 & [65.38, 67.95] \\
\textbf{B.9} & 31 & 22 & $-5.06$ & $[-11.80, +1.69]$ & 32.63 & [28.21, 30.77] \\
\textbf{B.10} & 66 & 54 & $-6.74$ & $[-14.61, +1.12]$ & 69.47 & [69.23, 71.79] \\
\textbf{B.11} & 56 & 51 & $-2.81$ & $[-9.55, +3.93]$ & 58.95 & [65.38, 67.95] \\
\midrule
\multicolumn{7}{@{}>{\columncolor{cardPale}[0pt][0pt]}l@{}}{\textcolor{cardCatC}{\textbf{C}\enspace Domain reasoning failures}} \\
\textbf{C.1} & 40 & 26 & $-7.87$ & $[-14.61, -1.12]$ & 42.11 & [33.33, 35.90] \\
C.2 & 9 & 8 & $-0.56$ & $[-5.06, +3.37]$ & 9.47 & [10.26, 12.82] \\
C.3 & 2 & 6 & $+2.25$ & $[-0.56, +5.62]$ & 2.11 & [7.69, 10.26] \\
C.4 & 2 & 2 & $+0.00$ & $[+0.00, +0.00]$ & 2.11 & [2.56, 5.13] \\
C.5 & 3 & 3 & $+0.00$ & $[+0.00, +0.00]$ & 3.16 & [3.85, 6.41] \\
C.6 & 2 & 2 & $+0.00$ & $[+0.00, +0.00]$ & 2.11 & [2.56, 5.13] \\
C.7 & 2 & 2 & $+0.00$ & $[-2.25, +2.25]$ & 2.11 & [2.56, 5.13] \\
C.8 & 4 & 1 & $-1.69$ & $[-3.93, +0.00]$ & 4.21 & [1.28, 3.85] \\
\bottomrule
\end{tabular}

\end{table}

\paragraph{Diagnosis procedure.}
We use the fixed \val{SrcTaxonomyCodes}-code taxonomy and two-stage ATLAS procedure (failure-point analysis, then code mapping) with GPT-5.6-Sol, temperature~1.0, four workers and a 300-second per-call timeout. The target ten-code set is fixed before diagnosis. Inputs withhold arm, model identity, reward, evaluation-verifier output and the target-code set, while retaining feedback actually visible to the agent. Each trajectory uses a uniform projection of at most 48 steps and 128 evidence references, with up to 32 slots reserved for original model-response summaries. Original responses and native parser feedback distinguish valid protocol output from its ATIF rendering; omitted steps do not establish that an action never occurred. Full prompts, responses and evidence references are archived.

\paragraph{Rates and missing-label bounds.}
For each code with $h$ observed hits and $u$ unsuccessful attempts without a valid diagnosis, the per-attempt rate is $h/N$ with $N=178$, and the failure-conditional rate lies in $[h/F,(h+u)/F]$, where $F$ is the number of unsuccessful attempts (95 for Base; 78 for \method{}-27B). Successful attempts are not diagnosed, and one failure can carry several codes, so these are occurrence counts, not exclusive causes of failure.

\paragraph{Statistical inference.}
Confidence intervals use 10{,}000 paired task-cluster bootstrap draws that keep both trials and both models of a task together; they reflect task resampling only and are not adjusted for multiple comparisons. The interval for the targeted-minus-non-targeted change, $[-5.73,+1.40]$, includes zero. Relative to Base, the targeted and non-targeted means fall by 17.0\% and 22.8\%, close to the 17.9\% reduction in unsuccessful attempts, so the gap between them is also compatible with a reduction in failures that is uniform across codes.

\subsection[Evidence-task split and additional benchmarks]{Evidence-task split and additional benchmarks}
\label{app:evidence_split}
\begin{table}[tbp]\centering\small
\caption{\textbf{Gain by evidence group and on other benchmarks.} All differences are \method{}-27B minus Base, with paired task-cluster bootstrap intervals (10{,}000 draws). SWE-bench Verified: 200 randomly drawn tasks.}
\label{tab:evidence_split}
\setlength{\tabcolsep}{4pt}
\begin{tabular}{@{}lrcccc@{}}
\toprule
& & \multicolumn{2}{c}{\textbf{Success (\%)}} & \multicolumn{2}{c}{\textbf{Change (pp)}} \\
\cmidrule(lr){3-4}\cmidrule(l){5-6}
\textbf{Group} & \textbf{Tasks} & Base & \method{}-27B & $\Delta$ & 95\% CI \\
\midrule
\multicolumn{6}{@{}>{\columncolor{cardPale}[0pt][0pt]}l@{}}{\textcolor{cardCatB}{\textbf{Terminal-Bench~2.1, two trials per task}}} \\
Supplied failure evidence & 41 & 22.0 & 40.2 & $+18.3$ & $[+8.5, +29.3]$ \\
Other tasks & 48 & 67.7 & 69.8 & $+2.1$ & $[-4.2, +8.3]$ \\
\quad Base not at ceiling & 19 & 18.4 & 26.3 & $+7.9$ & $[-5.3, +23.7]$ \\
\midrule
\multicolumn{6}{@{}>{\columncolor{cardPale}[0pt][0pt]}l@{}}{\textcolor{cardCatB}{\textbf{Other benchmarks}}} \\
SWE-bench Verified (1 attempt) & 200 & 76.5 & 76.5 & $0.0$ & $[-4.5, +4.5]$ \\
Aider Polyglot (3 attempts) & 225 & 47.9 & 49.0 & $+1.2$ & $[-1.5, +3.9]$ \\
\bottomrule
\end{tabular}
\end{table}
We split the \val{SrcTasks} Terminal-Bench~2.1 tasks by whether they supplied failure evidence for at least one of the ten selected codes, reconstructing the groups from the diagnosis records with the target-selection rule of Section~\ref{sec:contract} and freezing them before inspecting any per-group result. Table~\ref{tab:evidence_split} uses the two trials analyzed in Section~\ref{sec:failure_modes}, with paired task-cluster bootstrap intervals (10{,}000 draws).
On SWE-bench Verified and Aider Polyglot, training on the constructed environments does not degrade performance.

\section{Compute and token usage}
\label{app:compute}
Table~\ref{tab:compute} reports the token usage and GPU time of each stage. Constructing one statically valid environment (source-task selection and artifact generation) takes on average \val{CompInPerEnvK}K input tokens, of which \val{CompCachedPerEnvK}K are cache hits, and \val{CompOutPerEnvK}K output tokens of GPT-5.6-Sol; no GPU is needed until the learner is rolled out. Training \method{}-27B, including base sampling, RFT, and curriculum GRPO, takes \val{CompTrainHours} H200-hours. Input tokens are summed over requests and therefore count repeated context across the turns of a trajectory. H200-hours are allocated GPU time (GPUs $\times$ wall time), including model loading and idle time. We report no monetary cost, because provider prices were not recorded.

\begin{table}[htbp]\centering\footnotesize
\caption{\textbf{Compute and token usage.} TB2.1: Terminal-Bench~2.1. Tokens in millions; Cached: cached input tokens, where recorded. H200-h: allocated H200 GPU-hours; --- for hosted API calls or where the allocation was shared with other runs. For RFT, the input column gives supervised tokens. Artifact generation counts the 2,439 of 2,500 calls with usage records, and learner rollouts the 2,055 of 2,110 rollouts with token counters. \textsuperscript{\ddag}Estimated by scaling the token counts of trials~1--2 to all five trials.}
\label{tab:compute}
\setlength{\tabcolsep}{2.5pt}
\vspace{2pt}
\begin{tabular}{@{}lllrrrr@{}}
\toprule
& & & \multicolumn{3}{c}{\textbf{Tokens (M)}} & \textbf{GPU} \\
\cmidrule(lr){4-6}\cmidrule(l){7-7}
\textbf{Stage} & \textbf{Model} & \textbf{Volume} & Input & Cached & Output & H200-h \\
\midrule
\multicolumn{7}{@{}>{\columncolor{cardPale}[0pt][0pt]}l@{}}{\textcolor{cardCatB}{\textbf{Construction}}} \\
Failure diagnosis & GPT-5.6-Sol & 289 calls & 9.7 & --- & 0.9 & --- \\
Source-task selection & GPT-5.6-Sol & 185 calls & 114.1 & 98.6 & 2.2 & --- \\
Artifact generation & GPT-5.6-Sol & 2,500 calls & 159.3 & 123.9 & 7.1 & --- \\
Learner rollouts & Qwen3.6-27B & 2,110 rollouts & 246.2 & --- & 19.0 & 1,163 \\
Re-diagnosis of failures & GPT-5.6-Sol & 831 calls & 15.9 & --- & 2.2 & --- \\
\midrule
\multicolumn{7}{@{}>{\columncolor{cardPale}[0pt][0pt]}l@{}}{\textcolor{cardCatB}{\textbf{Training}}} \\
Base sampling & Qwen3.6-27B & 1,800 rollouts & 190.3 & --- & 7.8 & 76 \\
RFT & Qwen3.6-27B & 392 steps & 6.3 & --- & --- & 204 \\
Curriculum GRPO & Qwen3.6-27B & 12,600 rollouts & 2,125.0 & --- & 81.7 & 1,175 \\
\midrule
\multicolumn{7}{@{}>{\columncolor{cardPale}[0pt][0pt]}l@{}}{\textcolor{cardCatB}{\textbf{Evaluation}}} \\
TB2.1 evaluation & Qwen3.6-27B & 445 attempts & 292.2 & --- & 16.8 & 470 \\
TB2.1 evaluation & \method{}-27B & 445 attempts & 335.1\textsuperscript{\ddag} & --- & 15.5\textsuperscript{\ddag} & --- \\
Q2 diagnosis & GPT-5.6-Sol & 156 calls & 5.3 & --- & 0.5 & --- \\
\bottomrule
\end{tabular}

\end{table}

\end{document}